\documentclass[letterpaper]{article}
\usepackage{aaai2027}
\usepackage[hyphens]{url}
\usepackage{graphicx}
\usepackage{natbib}
\usepackage{caption}
\usepackage{algorithm}
\usepackage{algorithmic}
\usepackage{amsmath}
\usepackage{booktabs}
\usepackage{multirow}
\usepackage{amssymb}
\usepackage{makecell}
\usepackage{afterpage}
\usepackage{newfloat}
\usepackage{listings}

\newcommand{\best}[1]{\textbf{#1}}
\newcommand{\second}[1]{\underline{#1}}
\DeclareCaptionStyle{ruled}{labelfont=normalfont,labelsep=colon,strut=off}
\floatstyle{ruled}
\newfloat{listing}{tb}{lst}{}
\floatname{listing}{Listing}
\title{CompVecFont: Component-aware Autoregressive Generation for Vector Fonts}
\author{
    Hao Yuan\textsuperscript{\rm 1},
    Cheng Xu\textsuperscript{\rm 2},
    Xing Chen\textsuperscript{\rm 1}\corresponding,
    Zhouhui Lian\textsuperscript{\rm 2}
}
\affiliations{
    \textsuperscript{\rm 1}College of Computer and Data Science, Fuzhou University, Fuzhou, China\\
    \textsuperscript{\rm 2}Wangxuan Institute of Computer Technology, Peking University, Beijing, China\\
    241020043@fzu.edu.cn, 2400010870@stu.pku.edu.cn, chenxing@fzu.edu.cn, lianzhouhui@pku.edu.cn
}

\begin{document}

\maketitle
\begin{figure*}[!t]
  \centering
    \includegraphics[width=0.9\linewidth]{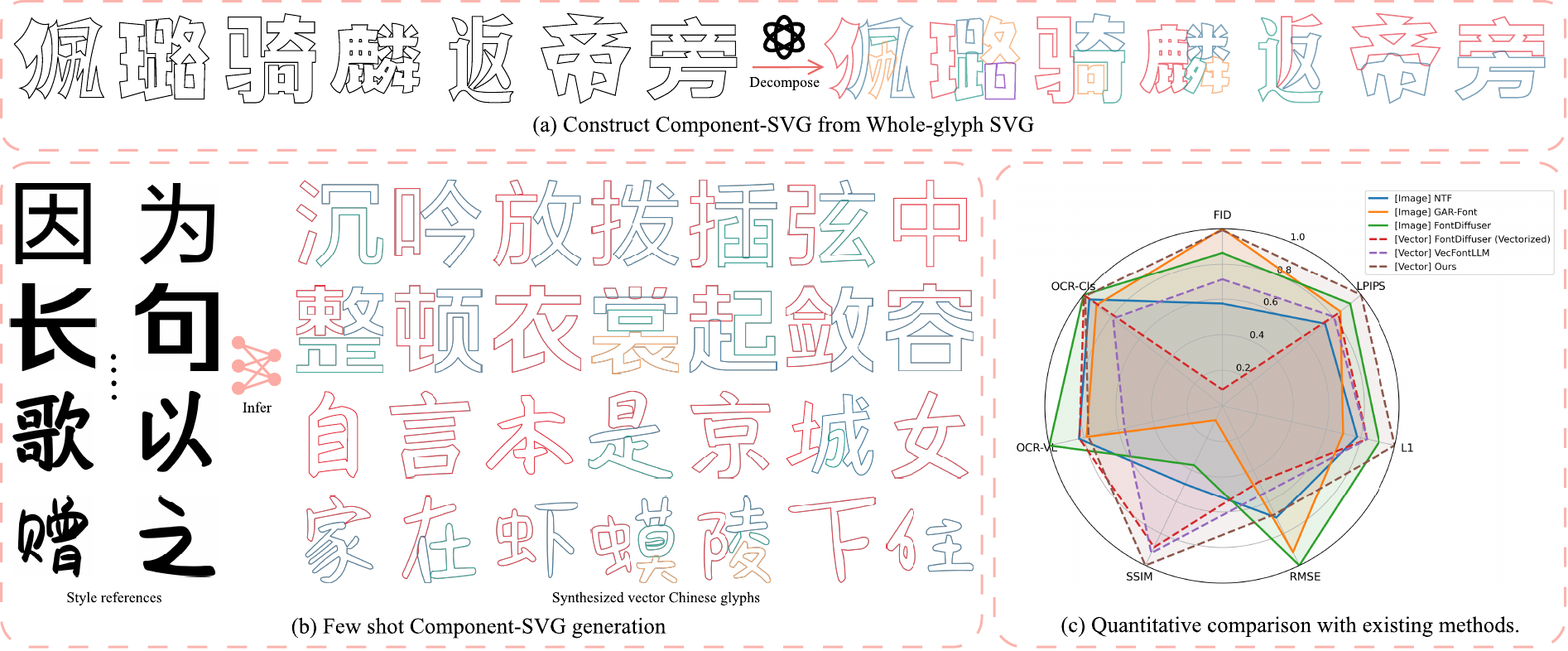}
    \caption{
    Overview of our component-aware raster-vector autoregressive framework.
    (a) We construct Component-SVGs from existing whole-glyph SVGs through component-aware SVG decomposition.
    (b) Given a few style references, our method generates Component-SVG glyphs.
    (c) Quantitative comparison with existing raster and vector Chinese font generation methods.
    }
  \label{fig:teaser}
\end{figure*}
\begin{abstract}

The automatic generation of high-quality vector fonts remains challenging, particularly for Chinese, which contains a large number of structurally complex glyphs. Existing font generation methods mainly fall into two categories: 1) methods that synthesize raster glyph images, and 2) methods that directly generate vector outlines. The former can produce visually pleasing results but cannot provide editable vector glyphs, while the latter often fails to construct complete and correct shapes for complex Chinese characters. One possible reason is that conventional SVG representations describe a glyph as a set of contours without considering the recurring component structures of Chinese characters. In this paper, we propose CompVecFont, a component-aware raster-vector autoregressive framework for high-quality Chinese vector font generation. More specifically, we introduce Component-SVG, a vector representation that organizes a glyph into semantic component instances and their corresponding contours. We also develop an automatic pipeline to convert whole-glyph SVGs into Component-SVGs and construct a large-scale component-structured vector font dataset. Based on this representation, our framework jointly models component image tokens and Component-SVG tokens. The image tokens provide dense visual information for learning glyph appearance from content and style conditions, while the Component-SVG tokens preserve component structures, contour geometry, and editability. Both qualitative and quantitative experiments have been conducted to demonstrate that our method achieves competitive results compared with existing raster and vector font generation methods. Furthermore, it can directly generate complete and editable Component-SVG glyphs, providing a practical solution for large-scale Chinese vector font generation.

\end{abstract}
\par
\begin{links}
    \link{Code}{https://github.com/yh7383/CompVecFont}
\end{links}
\par
\section{Introduction}

Designing a complete Chinese font is costly and time-consuming, since thousands of characters must be created with carefully adjusted vector outlines while maintaining a consistent style. Few-shot font synthesis provides a promising way to reduce this burden by generating the remaining glyphs from a small number of reference characters. However, synthesizing high-quality glyph images alone is insufficient for practical font production. Font designers therefore prefer methods that can directly generate editable vector glyphs. Representing glyph components as independent vector elements allows designers to reuse and edit them.

Existing font generation methods generally fall into two categories: 1) methods that synthesize glyphs in the raster modality, and 2) methods that directly generate vector glyphs. Raster-based approaches~\cite{cggan, mxfont, iffont, difffont, fontdiffuser, hfhfont, garfont} model glyphs in the dense pixel space and are capable of producing high-quality glyph images. However, raster images do not contain editable vector paths and therefore cannot be directly used in practical font design workflows. Although existing vectorization techniques can convert raster results into SVGs, the recovered outlines often contain inaccurate segments, discontinuous curves, and contour artifacts, requiring substantial manual correction. In comparison, direct vector generation is more suitable for font production, since the generated SVG paths and Bézier curves can be readily edited by designers. However, this task requires the joint modeling of drawing commands, path topology, coordinates, and Bézier control points. It becomes particularly challenging for Chinese characters, which often contain complex structures and long SVG sequences. Consequently, existing vector font generation methods~\cite{svgvae, deepsvg, deepvecfont, deepvecfontv2, dualvector, vecfusion} still have difficulty constructing complete and accurate outlines for complex Chinese glyphs.

Recently, several studies, such as VecGlypher~\cite{vecglypher} and VecFontLLM~\cite{vecfontllm}, have explored the use of multimodal large language models (MLLMs) for vector glyph generation. VecGlypher mainly targets Latin characters and generates vector glyphs from text prompts or reference images. VecFontLLM further extends this direction to Chinese vector font generation by decoupling different elements of the vector representation, demonstrating the potential of MLLMs for this task. However, its generalization to unseen font styles remains limited, and incorrect glyph structures may be produced, particularly for Chinese characters with complex component compositions.

We believe that effective Chinese vector font generation requires explicit modeling of character composition, since many Chinese characters share recurring components. For example, CVFont~\cite{CVFont} shows that a large proportion of Chinese characters can be constructed from a limited set of reusable components. Instead of representing a glyph as a collection of vector contours, we represent it as a set of component instances with their corresponding contours, termed Component-SVG. By assigning explicit component semantics to individual contours, Component-SVG allows the model to learn structural patterns shared by different characters. In contrast, conventional glyph-level SVGs may contain contours that cross or merge multiple components, making their component semantics ambiguous. However, Component-SVGs are not directly available in existing font files and therefore need to be constructed automatically.

Even with Component-SVG, directly learning vector glyph generation from complex content and style conditions remains difficult. Vector generation requires the model to predict long sequences containing path structures, drawing commands, and Bézier control points. Raster glyph images, by comparison, are easier to generate because they represent glyph shapes as dense and continuous visual patterns. We therefore introduce image tokens as an intermediate modality to provide visual guidance for Component-SVG generation.

Based on these observations, we propose a component-aware raster-vector autoregressive framework for Chinese vector font generation. Our method contains two key designs. First, we introduce Component-SVG, a component-aware vector representation that organizes a Chinese glyph into semantic component instances and their associated contours. To construct large-scale Component-SVG data, we manually annotate component skeletons and develop a component-aware SVG decomposition method to obtain a reliable seed dataset. We then train a component mask predictor using this dataset. Together with the proposed SVG decomposition method, the predictor enables existing whole-glyph SVGs to be automatically converted into Component-SVGs at scale, as shown in Figure~\ref{fig:teaser}(a). Second, we design a unified raster-vector autoregressive model that first generates component-level image tokens and then predicts the corresponding Component-SVG tokens. The image tokens provide dense visual information about glyph shape and style, while the Component-SVG tokens describe editable vector contours with explicit component structures.

Extensive experiments demonstrate that our method achieves competitive performance compared with existing raster-based font generation methods while directly producing editable Component-SVG glyphs, as shown in Figure~\ref{fig:teaser}(b) and (c). Ablation studies further verify the effectiveness of the Component-SVG representation and image-token guidance for Chinese vector glyph generation.

The major contributions of this paper are threefold:
\begin{itemize}
    \item We introduce Component-SVG, a component-aware vector representation that organizes each Chinese glyph into semantic components and their contours, providing explicit component structures for vector font generation.
    \item We develop an automatic Component-SVG construction pipeline to convert large-scale whole-glyph SVGs into Component-SVGs, resulting in a corpus containing six million Component-SVG glyphs.
    \item We propose a unified raster-vector autoregressive framework that jointly models component-level image tokens and Component-SVG tokens. Experiments demonstrate competitive rasterized quality while directly generating editable component-structured vector glyphs.
\end{itemize}
\par
\section{Related Work}

\paragraph{Font Generation}
Font generation methods can be broadly divided into raster-based and vector-based approaches.
Benefiting from dense pixel representations and advances in image generation models~\cite{vae, gan, diffusion}, raster-based methods have achieved strong results in Chinese glyph synthesis~\cite{cggan, mxfont, ntf, hfhfont, fontdiffuser, difffont, garfont}, but their outputs cannot be directly used as editable font assets.
Vector generation produces scalable and editable paths, yet its discrete commands and complex geometry make Chinese glyphs difficult to model~\cite{deepsvg, deepvecfont, deepvecfontv2, dualvector, vecfusion}.
Recent methods such as VecGlypher~\cite{vecglypher} and VecFontLLM~\cite{vecfontllm} leverage MLLMs for direct vector font generation, but still face challenges in generalizing to unseen font styles and preserving the structure of complex Chinese characters.

Chinese font generation has also explored the compositional structure of characters through components.
Some raster-based methods~\cite{lffont, iffont, hfhfont} utilize component-level information to learn localized style representations or improve raster font synthesis.
For vector font generation, CVFont~\cite{CVFont} uses predefined components and predicts their spatial arrangements to synthesize complete glyphs.
However, existing component-based methods rely on predefined components, rather than automatically constructing component-level vector representations from glyph contours at scale.

\paragraph{MLLM-based SVG Generation}
Recent studies have explored the use of MLLMs for vector graphic generation.
Several works~\cite{starvector, iconshop, empowering, omnisvg} investigate supervised fine-tuning of MLLMs for SVG generation, while others~\cite{reasonsvg, svgen, rlrf4svg} further explore reinforcement learning~\cite{deepseek} and reasoning-based strategies to improve the generation quality of vector graphics.
Beyond generation methods, some studies focus on designing effective SVG representations~\cite{HiVG, empowering} or improving the understanding of vector structures~\cite{svgthinker, robosvg}.
Other works extend SVG generation to applications such as animated SVGs and layered vector graphics~\cite{internsvg, SemLayer, introsvg}.
However, these methods mainly target general vector graphic generation, rather than font style transfer and vector font generation.

\paragraph{Unified Multimodal Generation}
Several studies~\cite{deepvecfont, deepvecfontv2, vecfusion} have explored multimodal representations for vector font generation by aligning raster images with vector representations.
However, these approaches mainly learn shared latent representations or rely on cascaded pipelines, rather than using image modalities to directly guide end-to-end vector generation.
Recent vision-language generation models~\cite{mogao, janus, chameleon, mindomni, X-omni} further unify image and text modalities within a single framework by introducing discrete visual tokens.
These methods mainly focus on improving raster image generation quality, often with powerful image decoders such as diffusion models.
In contrast, we utilize image tokens as dense visual guidance for structured vector token generation.
\par
\section{Method}

\begin{figure*}[t]
  \centering
    \includegraphics[width=0.9\linewidth]{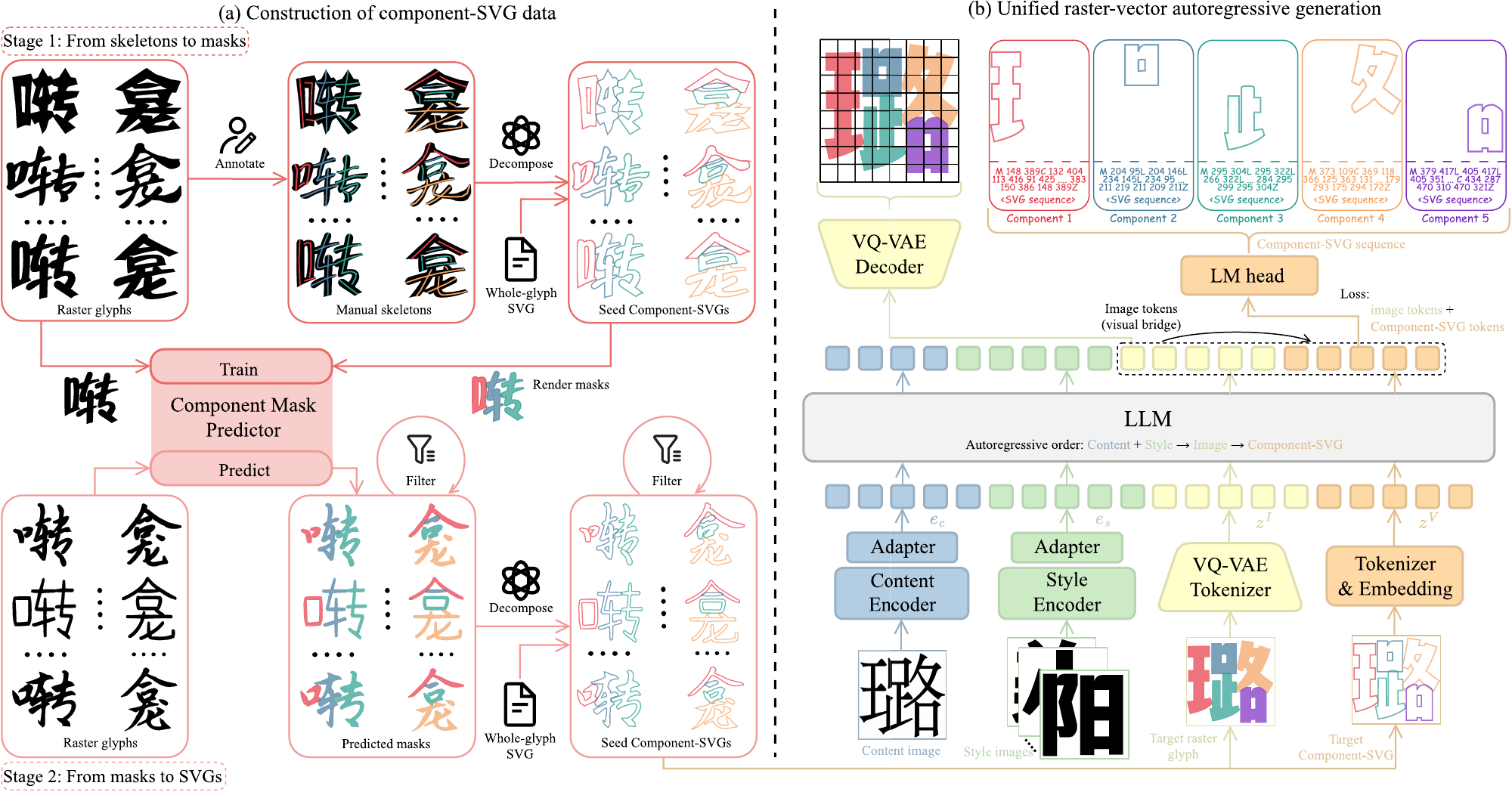}
    \caption{
    Overview of our method. 
    (a) Construction of Component-SVG data. 
    Stage 1: Construct a seed Component-SVG set from manual skeleton annotations and train a component mask predictor.
    Stage 2: Apply the predictor to whole-glyph SVGs and construct Component-SVGs through predicted masks and component-aware SVG decomposition.
    (b) Unified raster-vector generation.
    Content and style images are encoded as conditions.
    The autoregressive model predicts image tokens followed by Component-SVG tokens.
    Image tokens serve as visual guidance, while Component-SVG tokens generate editable vector glyphs.
    }
  \label{fig:main_framework}
\end{figure*}

As shown in Figure~\ref{fig:main_framework}, we propose a unified raster-vector autoregressive framework for Chinese vector font generation. Given a content glyph and several reference glyphs in the desired style, our model first generates component-level image tokens and then predicts editable Component-SVG tokens. To construct large-scale training data, we manually annotate component skeletons, use them to train a component mask predictor, and combine the predictor with component-aware SVG decomposition to convert whole-glyph SVGs into Component-SVGs. With the dataset, we train a unified autoregressive model in which the image tokens provide dense visual guidance for subsequent vector glyph generation.

\subsection{Component-SVG representation}
\label{sec:component-svg}

\begin{figure}
  \centering
    \includegraphics[width=1.0\linewidth]{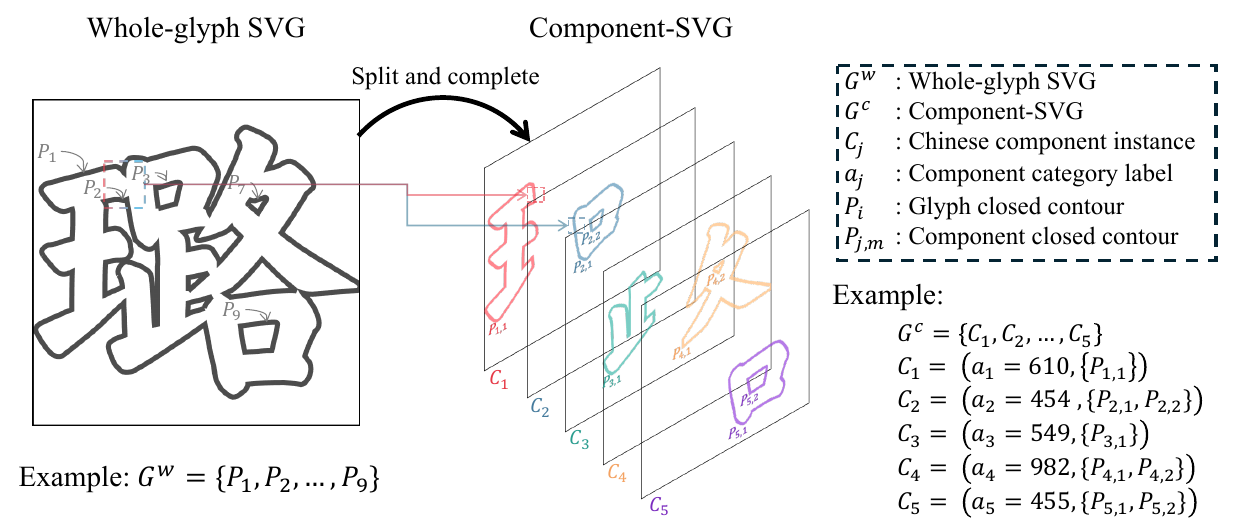}
    \caption{
Illustration of the whole-glyph SVG and Component-SVG. A whole-glyph SVG represents a glyph as a collection of contours. In contrast, Component-SVG organizes the same glyph into a set of semantic component instances, each associated with a component category and its own contours. Contours spanning multiple components are split and completed to form closed contours.
    }
  \label{fig:component_glyph}
\end{figure}

A standard SVG glyph is represented as a set of closed contours. We refer to this representation as a whole-glyph SVG:
\begin{equation}
  G^{w}=\left\{P_1, P_2, \ldots, P_N\right\},
  \label{eq:whole_glyph}
\end{equation}
where \(P_i\) denotes the \(i\)-th closed contour in the glyph outline.
This representation only captures contour-level geometry without semantic component information, overlooking the compositional structure of Chinese characters.

We introduce a Component-SVG representation that models a Chinese glyph as a set of component instances:
\begin{equation}
  G^{c}=\left\{C_1, C_2, \ldots, C_K\right\},
  \label{eq:component_glyph}
\end{equation}
where each component instance is represented as
\begin{equation}
  C_j=\left(a_j,\left\{P_{j,1}, P_{j,2}, \ldots, P_{j,M_j}\right\}\right),
  \label{eq:component_instance}
\end{equation}
where \(a_j\) denotes the component category label defined by CVFont~\cite{CVFont} and \(P_{j,m}\) denotes the \(m\)-th closed contour of the \(j\)-th component instance.
Unlike whole-glyph SVGs that only encode contours, Component-SVG represents glyphs as compositions of semantic Chinese components with their corresponding vector contours.

As shown in Figure~\ref{fig:component_glyph}, Component-SVG is not a simple regrouping of the original contours.
The component contours in \(G^{c}\) can be newly generated through contour splitting and boundary completion rather than directly copied from \(G^{w}\).
A whole-glyph contour can span touching or overlapping components (Figure~S1, Appendix~A of the extended version).
We therefore split such contours according to component regions and complete boundaries to obtain closed contours for individual component instances.

\subsection{Construction of Component-SVG}
\label{sec:Construction of Component-SVG}


Most existing font files only provide whole-glyph SVGs without component-level structures.
Therefore, we need an automatic approach to transform whole-glyph SVGs into Component-SVG at scale.
As shown in Figure~\ref{fig:main_framework} (a), we construct the corpus through a two-stage pipeline.
Stage 1 builds a manually annotated seed set to train a component mask predictor.
Stage 2 uses the predicted masks and component-aware SVG decomposition on whole-glyph SVGs.

\paragraph{Stage 1: From skeletons to masks.}
We first construct a seed set from manual skeleton annotations, as shown in Figure~\ref{fig:main_framework} (a).
Specifically, we annotate 6,763 common Chinese characters in 59 fonts with component skeletons and category labels.
Such annotations provide lightweight component-level supervision without requiring manual mask drawing.

We then perform component-aware SVG decomposition to transform whole-glyph SVGs into Component-SVGs.
Given a whole-glyph SVG and the skeletons or masks of its component instances, the algorithm separates glyph contours according to component regions and outputs closed vector contours assigned to corresponding component instances.
When a contour spans multiple components, it is split and the resulting open boundaries are completed to obtain valid component contours.
See Appendix~B for details.

Finally, we rasterize seed component contours into component masks with category labels. Using these masks as training data, we train a component mask predictor based on the YOLO26 segmentation model~\cite{yolo26}. Given a raster glyph as input, the predictor outputs a set of component masks together with their category labels.

\paragraph{Stage 2: From masks to SVGs.}
We then apply the component mask predictor to large-scale raster glyph images, as shown in the bottom part of Figure~\ref{fig:main_framework} (a). 
For each glyph, the predictor outputs component masks with category labels. 

We apply the predicted component masks with corresponding whole-glyph SVGs to perform component-aware SVG decomposition at scale.
The automatic results are filtered by raster consistency and component-level checks (Appendix~C).
After filtering, we obtain about six million component-decomposed vector glyphs.

\subsection{Unified Raster-Vector Autoregressive Generation}

\begin{figure*}[t]
  \centering
    \includegraphics[width=0.9\linewidth]{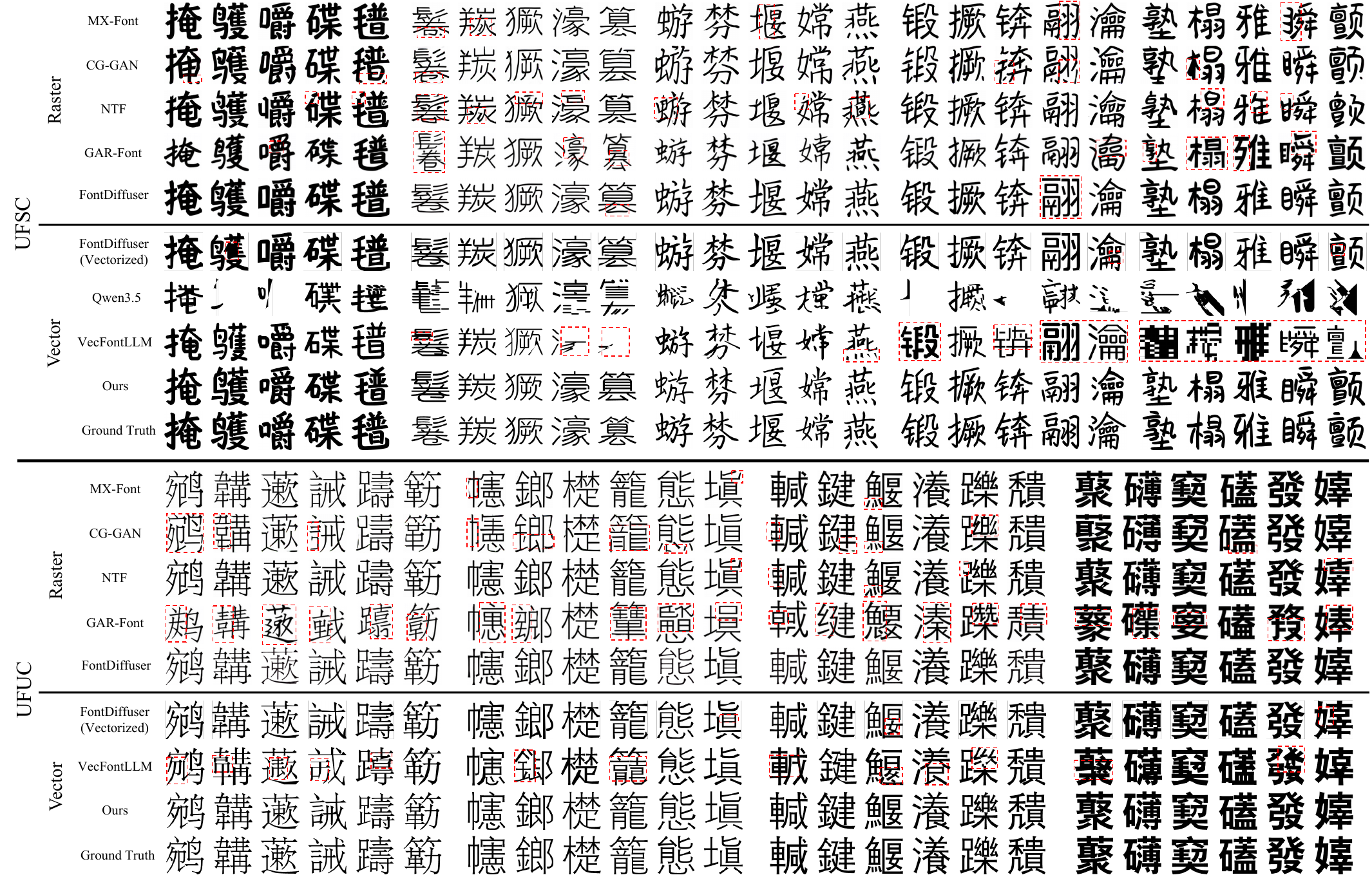}
    \caption{
    Qualitative comparison with raster- and vector-based font generation methods.
    Red boxes indicate generation errors.
    }
  \label{fig:comparison}
\end{figure*}

\paragraph{Prompt and target format.}
Each training example is formatted as a multimodal prompt followed by an image target and a vector target.
The prompt contains a content glyph image and style reference glyph images.
The image target is a color-coded rendering of Component-SVG, paired with its corresponding SVG tokens as the vector target.

A generic text tokenizer is inefficient for SVG sequences due to fragmented path commands and coordinates.
We serialize each Component-SVG as a structured sequence of components, where each instance contains its category label and contour paths encoded by dedicated command tokens and discretized coordinate tokens (Appendix~D.3).

\paragraph{Unified sequence modeling.}
Our component-aware model uses the Janus-Pro-1B Transformer and VQ-VAE image tokenizer and decoder~\cite{janus}. Separate ViT-Base/16 encoders~\cite{vit} extract content and style features. We further train the style encoder with supervised contrastive learning~\cite{supcon}. Two adapters project these features into the Transformer's embedding space as content embedding \(e_c\) and style embedding \(e_s\).

Let \(z^I=(z^I_1,\ldots,z^I_m)\) and \(z^V=(z^V_1,\ldots,z^V_n)\) denote the image and Component-SVG tokens, respectively.
They are concatenated after the condition embeddings as a unified autoregressive sequence, with joint distribution factorized as
\begin{equation}
    \begin{aligned}
    p(z^I,z^V \mid e_c,e_s)
    &=
    \prod_{i=1}^{m} p(z^I_i \mid e_c,e_s,z^I_{<i}) \\
    &\quad \cdot
    \prod_{j=1}^{n} p(z^V_j \mid e_c,e_s,z^I,z^V_{<j}) .
    \end{aligned}
    \label{eq:unified_generation}
\end{equation}
We train with the next-token loss \(\mathcal{L}=\mathcal{L}_{\mathrm{img}}+\lambda\mathcal{L}_{\mathrm{svg}}\), where the two terms measure cross-entropy on image and Component-SVG tokens, respectively. At inference, the model generates image tokens first and uses their embeddings to guide Component-SVG generation.
\par
\section{Experiments}

\subsection{Experimental Setup}

\paragraph{Datasets.}
We evaluate Chinese font generation under three settings. \textbf{Seen Font Seen Character (SFSC)} contains 1,294 training fonts, each covering 6,763 characters. \textbf{Unseen Font Seen Character (UFSC)} evaluates generalization to unseen font styles using 12 unseen fonts and the same character set. \textbf{Unseen Font Unseen Character (UFUC)} further evaluates generalization to both unseen fonts and unseen characters, using 4 unseen fonts and 12,640 unseen characters.

For Component-SVG training, we use \textbf{Component-SFSC (CSFSC)}, containing about six million valid Component-SVGs.
SFSC provides whole-glyph SVGs, while CSFSC provides Component-SVGs as vector supervision.
Although their contour structures differ, both can be rasterized into black-and-white glyph images for fair evaluation.

\paragraph{Baselines.}
We compare our method with raster font generation methods and vector glyph generation methods that produce editable glyph outlines. 
Both types of methods can be evaluated in the image space by rasterization~\cite{cairo}. Appendix~E.2 describes style-reference selection, rasterization, and vectorization.

\paragraph{Evaluation metrics.}
We evaluate all methods in the image space at a fixed resolution of \(511\times511\).
We report FID~\cite{fid}, LPIPS~\cite{lpips}, L1, RMSE, and SSIM~\cite{ssim} for quantitative comparison. 
Lower FID, LPIPS, L1, and RMSE are better, while higher SSIM is better.

\begin{table*}
  \centering

  \setlength{\tabcolsep}{4.0pt}
  \renewcommand{\arraystretch}{1.08}

  \resizebox{\linewidth}{!}{
  \begin{tabular}{@{}ll|ccccc|ccccc@{}}
    \toprule

    \multirow{2}{*}{Output Type}
    & \multirow{2}{*}{Method}
    & \multicolumn{5}{c|}{UFSC}
    & \multicolumn{5}{c}{UFUC} \\

    &
    & FID$\downarrow$
    & LPIPS$\downarrow$
    & L1$\downarrow$
    & RMSE$\downarrow$
    & SSIM$\uparrow$

    & FID$\downarrow$
    & LPIPS$\downarrow$
    & L1$\downarrow$
    & RMSE$\downarrow$
    & SSIM$\uparrow$ \\

    \midrule

    \multirow{5}{*}{Raster}
    & MX-Font
    & 43.425 & 0.427 & 0.255 & 0.462 & 0.519
    & 79.906 & 0.346 & 0.213 & 0.408 & 0.533
    \\

    & CG-GAN
    & 30.251 & 0.505 & 0.308 & 0.517 & 0.483
    & 62.113 & 0.481 & 0.301 & 0.504 & 0.455
    \\

    & NTF
    & 23.603 & 0.411 & 0.241 & 0.449 & 0.565
    & 55.799 & 0.342 & 0.210 & 0.407 & 0.564
    \\

    & GAR-Font
    & \best{8.941} & 0.397 & 0.248
    & \second{0.428}
    & 0.498
    & 12.749 & 0.383 & 0.238
    & \second{0.404}
    & 0.474
    \\

    & FontDiffuser
    & 13.647 & \second{0.388} & \second{0.230} & \best{0.420} & 0.545
    & 12.697 & \best{0.316} & \best{0.200} & \best{0.377} & 0.543
    \\

    \midrule

    \multirow{4}{*}{Vector}
    & FontDiffuser (Vectorized)
    & 40.275 & 0.399 & 0.236 & 0.471 & 0.632
    & 62.719 & 0.344 & \second{0.209} & 0.443 & \best{0.635}
    \\

    & Qwen3.5
    & 30.238 & 0.441 & 0.255 & 0.483 & 0.625
    & -- & -- & -- & -- & --
    \\

    & VecFontLLM
    & 18.865 & 0.403 & 0.236 & 0.464
    & \second{0.638}
    & \second{7.394} & 0.383 & 0.241 & 0.476 & 0.602
    \\

    & Ours
    & \second{9.210}
    & \best{0.378}
    & \best{0.222}
    & 0.451
    & \best{0.651}
    & \best{5.678}
    & \second{0.335}
    & 0.211
    & 0.443
    & \second{0.634}
    \\

    \bottomrule
  \end{tabular}
  }
  \caption{
    Quantitative comparison with raster- and vector-based font generation methods under UFSC and UFUC settings.
    Our method achieves competitive performance across all metrics, demonstrating effective vector glyph synthesis.
    }
  \label{tab:comparison}  
\end{table*}

\subsection{Comparison with Existing Methods}

We trained the baselines on SFSC and used CSFSC for the Component-SVG stage of CompVecFont training.

\paragraph{Comparison with raster methods.}
As shown in Figure~\ref{fig:comparison}, raster-based methods achieve good visual results, but their raster representations still exhibit limitations, including blurred details, irregular stroke boundaries, and local artifacts such as stroke merging and discontinuity.
From Table~\ref{tab:comparison}, although these methods achieve strong performance on all metrics, our method achieves the best or second-best results on most metrics with editable SVG outputs.

\paragraph{Comparison with vector methods.}
We compare with vector-based methods and a vectorized version of the best-performing raster method, FontDiffuser.
For the vectorized FontDiffuser baseline, we converted its generated glyph images into SVGs using Vtracer~\cite{vtracer}.
We trained Qwen3.5-0.8B~\cite{team2026qwen3} with its visual encoder to extract style features, while specifying characters with text prompts to avoid content-style entanglement.
As shown in Figure~\ref{fig:comparison} and Table~\ref{tab:comparison}, most vector-based methods struggle to generate high-quality Chinese glyphs, resulting in structural failures and inconsistent font styles.
The vectorized version of FontDiffuser achieves strong visual and quantitative performance, but its vectorization process may introduce missing structures and disconnected contours.
Vectorization worsens FID, LPIPS, L1, and RMSE in both settings.
Our method achieves better results than vectorized FontDiffuser on most metrics.
Appendix~G.5 compares vector geometry (Table~S2) and drawing-command counts (Figure~S14).

\subsection{Ablation Study}

\begin{table*}[t]
  \centering

  \setlength{\tabcolsep}{3.5pt}
  \renewcommand{\arraystretch}{1.08}

  \resizebox{\linewidth}{!}{
  \begin{tabular}{@{}ll|ccccc|ccccc|ccccc@{}}
    \toprule

    \multirow{2}{*}{SVG Target}
    & \multirow{2}{*}{Image-Token Target}
    & \multicolumn{5}{c|}{UFSC (Complex)}
    & \multicolumn{5}{c|}{UFSC (Simple)}
    & \multicolumn{5}{c}{UFUC} \\

    &
    & FID$\downarrow$
    & LPIPS$\downarrow$
    & L1$\downarrow$
    & RMSE$\downarrow$
    & SSIM$\uparrow$

    & FID$\downarrow$
    & LPIPS$\downarrow$
    & L1$\downarrow$
    & RMSE$\downarrow$
    & SSIM$\uparrow$

    & FID$\downarrow$
    & LPIPS$\downarrow$
    & L1$\downarrow$
    & RMSE$\downarrow$
    & SSIM$\uparrow$ \\

    \midrule

    \multirow{2}{*}{Whole-glyph SVG}
    & None
    & 27.449 & 0.418 & 0.252 & 0.485 & 0.611
    & 19.839 & 0.384 & 0.223 & 0.454 & 0.663
    & 12.652 & 0.383 & 0.244 & 0.480 & 0.599
    \\

    & Glyph image
    & \second{14.031} & 0.412 & 0.247 & 0.479 & \second{0.618}
    & \second{9.640} & 0.379 & 0.219
    & \second{0.449} & \second{0.668}
    & \second{6.811} & \second{0.343} & \second{0.215}
    & \second{0.448} & \second{0.631}
    \\

    \midrule

    \multirow{3}{*}{Component-SVG}
    & None
    & 21.603 & \second{0.408} & \second{0.246}
    & \second{0.478} & 0.618
    & 17.720 & \second{0.378} & \second{0.219}
    & 0.450 & 0.668
    & 10.147 & 0.374 & 0.237 & 0.472 & 0.607
    \\

    & Glyph image
    & 14.961 & 0.427 & 0.258 & 0.489 & 0.607
    & 10.184 & 0.393 & 0.230 & 0.460 & 0.656
    & 9.788 & 0.362 & 0.225 & 0.458 & 0.624
    \\

    & Component image
    & \best{11.000} & \best{0.389} & \best{0.233}
    & \best{0.462} & \best{0.632}
    & \best{7.978} & \best{0.360} & \best{0.207}
    & \best{0.434} & \best{0.681}
    & \best{5.678} & \best{0.335} & \best{0.211}
    & \best{0.443} & \best{0.634}
    \\

    \bottomrule
  \end{tabular}
  }
  \caption{
  Ablation study of the SVG target and image-token target.
  ``None'' removes image-token prediction;
  ``Glyph image'' uses the black-and-white glyph image as the image-token target;
  and ``Component image'' uses the component-colored image.
  }
  \label{tab:ablation}
\end{table*}

\begin{table*}[!t]
  \centering
  \resizebox{\linewidth}{!}{
  \begin{tabular}{@{}l|ccccc|cccc|c@{}}
    \toprule
    \multirow{2}{*}{OCR method} 
      & \multicolumn{5}{c|}{Image-based methods [\%]} 
      & \multicolumn{4}{c|}{Vector-based methods [\%]} 
      & \multirow{2}{*}{\makecell{Ground truth [\%]}} \\
    & \makecell{MX-Font} 
      & \makecell{CG-GAN} 
      & NTF 
      & \makecell{GAR-Font}
      & \makecell{Font-Diffuser} 
      & \makecell{FontDiffuser (Vectorized)} 
      & Qwen3.5 
      & \makecell{VecFont-LLM} 
      & Ours 
      &  \\
    \midrule
    \makecell{PaddleOCR-VL} 
      & \second{81.26}
      & 62.34 
      & 77.08 
      & 75.35
      & \best{83.88}
      & 76.95 
      & 44.16
      & 66.64 
      & 74.90 
      & 81.79 \\
    \makecell{6763-classifier } 
      & 99.46
      & 98.70  
      & 98.11 
      & 95.91
      & \best{99.86}
      & \second{99.77}
      & 57.04
      & 90.76 
      & 99.39 
      & 99.93 \\
    \bottomrule
  \end{tabular}
  }
  \caption{OCR accuracy comparison.}
  \label{tab:ocr}
\end{table*}

\begin{figure}[t]
  \centering
    \includegraphics[width=0.85\linewidth]{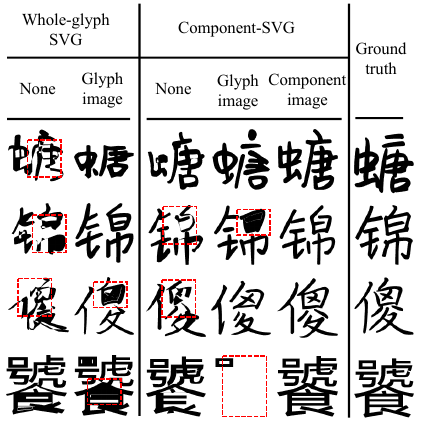}
    \caption{
    Qualitative results of ablation study.
    }
    \label{fig:ablation}
\end{figure}

We divide UFSC by component count: characters with fewer than four component instances are treated as simple, and the others as complex.
Table~\ref{tab:ablation} and Figure~\ref{fig:ablation} evaluate the effects of Component-SVG and image-token prediction.

\paragraph{Component-SVG.}
Without image tokens, Component-SVG outperforms whole-glyph SVG on all metrics.
The FID reduction is larger for complex than for simple characters.
This indicates that explicit component structure is particularly useful for complex characters.

\paragraph{Image tokens.}
Adding glyph image tokens improves whole-glyph SVG generation.
For Component-SVG, however, black-and-white glyph image tokens are not consistently helpful because they do not reveal boundaries between connected components.
Component image tokens provide component-aligned raster supervision and improve all metrics across the three settings.
These results support the joint use of component image and Component-SVG tokens.

\subsection{Reliability Analysis}

\begin{table}[t]
  \centering
  \resizebox{\linewidth}{!}{
    \begin{tabular}{@{}lccc@{}}
      \toprule
      \multirow{2}{*}{Method} 
      & \makecell{Component\\ID Acc} $\uparrow$ 
      & \makecell{Component\\Number Acc} $\uparrow$ 
      & Valid SVG $\uparrow$ \\
      \midrule
      Component-SVG
      & 0.9576
      & 0.9620 
      & 0.9966 \\
      
      Glyph image + Component-SVG
      & 0.0549
      & 0.0560
      & 0.9276 \\
      
      Component image + Component-SVG
      & 0.9375
      & 0.9449
      & 0.9999 \\
      
      \bottomrule
    \end{tabular}
  }
  \caption{Generated Component-SVG reliability evaluation.}
  \label{tab:component_reliability}
\end{table}

\paragraph{Component reliability.}
We evaluate the reliability of generated Component-SVGs from component identification accuracy, component number accuracy, and SVG validity.
As shown in Table~\ref{tab:component_reliability}, the generated Component-SVGs achieve high accuracy in both component categories and component numbers, with a valid SVG ratio close to 100\%.
The full model has the highest valid SVG rate, while the vector-only variant leads on component ID and count accuracy.


\paragraph{Character recognition reliability.}
We evaluate the character recognition accuracy of generated glyphs using two OCR models: the 6763-character classifier trained on the target character set and PaddleOCR-VL~\cite{paddleocr}, a general OCR model.
As shown in Table~\ref{tab:ocr}, our method achieves competitive OCR accuracy compared with image-based methods.
Although FontDiffuser obtains the best performance under PaddleOCR-VL, our method achieves 99.39\% accuracy with the 6763-character classifier, indicating that the glyphs preserve character identity.

\begin{table}[t]
  \centering
  \resizebox{\columnwidth}{!}{
  \begin{tabular}{@{}lccc@{}}
    \toprule
    Representation 
    & L1 $\downarrow$
    & RMSE $\downarrow$
    & SSIM $\uparrow$ \\
    \midrule
    Glyph image + Whole-glyph SVG
    & 0.0369
    & 0.155
    & 0.893 \\

    Glyph image + Component-SVG
    & 0.0390
    & 0.159
    & 0.895 \\

    Component image + Component-SVG
    & \textbf{0.0318}
    & \textbf{0.143}
    & \textbf{0.896} \\

    \bottomrule
  \end{tabular}
  }
  \caption{Raster-vector rendering consistency evaluation.}
  \label{tab:raster_vector}
\end{table}

\paragraph{Raster-vector consistency.}
To verify that Component-SVG generation preserves image token information, we measure the consistency between images decoded from image tokens and SVG renderings using L1, RMSE, and SSIM.
In Table~\ref{tab:raster_vector}, the component-colored image and Component-SVG pair yields the closest raster--vector agreement across all three metrics.

\begin{figure}[t]
  \centering
    \includegraphics[width=1\linewidth]{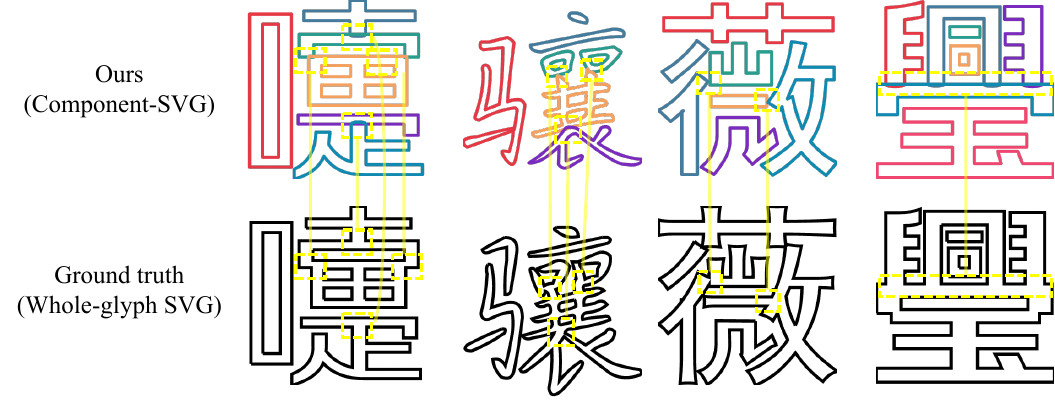}
    \caption{
    Comparison between generated Component-SVGs and ground-truth whole-glyph SVGs.
    Yellow boxes highlight contour differences, where Component-SVGs separate component contours that are merged in whole-glyph SVGs.
    }
    \label{fig:component_vs_whole}
\end{figure}

\paragraph{Component-SVG generation analysis.}
As shown in Figure~\ref{fig:component_vs_whole}, whole-glyph SVGs represent glyphs as closed contours without explicit component semantics, where contours may span multiple components depending on font styles.
With Component-SVG supervision from CSFSC, our model learns component-aware glyph structures instead of directly modeling ambiguous whole-glyph contours.
In the highlighted regions, the generated Component-SVG separates contours that span multiple components in the whole-glyph SVG.




\par
\section{Conclusion and Limitation}

CompVecFont generates editable Chinese glyphs by first predicting component-colored image tokens and then generating the corresponding Component-SVG tokens. Our decomposition pipeline converts whole-glyph outlines into labeled component contours at scale. Generated component images can exhibit low contrast or merge strokes from adjacent components, and vector outputs can contain invalid structures. Future work will use raster-derived geometric constraints to improve component separation and structural validity.
\par
\section*{Acknowledgments}
This work was supported by the National Natural Science Foundation of China
(Grant Nos. 62372015 and 92582105), the Leading Projects in Key Research
Fields of Language Funded by the National Language Commission, the Center
For Chinese Font Design and Research, and the Fujian Provincial Artificial
Intelligence Industry Development Technology Project (Grant No. 2025H0042).
\par
\bibliography{aaai2027}

@inproceedings{cggan,
  title={Look Closer To Supervise Better: One-Shot Font Generation via Component-Based Discriminator},
  author={Kong, Yuxin and Luo, Canjie and Ma, Weihong and Zhu, Qiyuan and Zhu, Shenggao and Yuan, Nicholas and Jin, Lianwen},
  booktitle={Proceedings of the IEEE/CVF Conference on Computer Vision and Pattern Recognition},
  pages={13482--13491},
  year={2022}
}

@inproceedings{mxfont,
  title={Multiple Heads Are Better Than One: Few-Shot Font Generation With Multiple Localized Experts},
  author={Park, Song and Chun, Sanghyuk and Cha, Junbum and Lee, Bado and Shim, Hyunjung},
  booktitle={Proceedings of the IEEE/CVF International Conference on Computer Vision},
  pages={13900--13909},
  year={2021}
}

@article{fontdiffuser,
  title={{FontDiffuser}: One-Shot Font Generation via Denoising Diffusion with Multi-Scale Content Aggregation and Style Contrastive Learning},
  author={Yang, Zhenhua and Peng, Dezhi and Kong, Yuxin and Zhang, Yuyi and Yao, Cong and Jin, Lianwen},
  volume={38},
  number={7},
  pages={6603--6611},
  year={2024},
  doi={10.1609/aaai.v38i7.28482},
  journal={Proceedings of the AAAI Conference on Artificial Intelligence}
}

@inproceedings{ntf,
  title={Neural Transformation Fields for Arbitrary-Styled Font Generation},
  author={Fu, Bin and He, Junjun and Wang, Jianjun and Qiao, Yu},
  booktitle={Proceedings of the IEEE/CVF Conference on Computer Vision and Pattern Recognition},
  pages={22438--22447},
  year={2023}
}

@article{difffont,
  title={{Diff-Font}: Diffusion Model for Robust One-Shot Font Generation},
  author={He, Haibin and Chen, Xinyuan and Wang, Chaoyue and Liu, Juhua and Du, Bo and Tao, Dacheng and Yu, Qiao},
  journal={International Journal of Computer Vision},
  volume={132},
  number={11},
  pages={5372--5386},
  year={2024},
  publisher={Springer},
  doi={10.1007/s11263-024-02137-0}
}

@article{hfhfont,
  title={{HFH-Font}: Few-shot Chinese Font Synthesis with Higher Quality, Faster Speed, and Higher Resolution},
  author={Li, Hua and Lian, Zhouhui},
  journal={ACM Transactions on Graphics},
  volume={43},
  number={6},
  pages={1--16},
  year={2024},
  publisher={ACM New York, NY, USA},
  doi={10.1145/3687994}
}

@inproceedings{garfont,
  title={Beyond Patches: Global-aware Autoregressive Model for Multimodal Few-Shot Font Generation},
  author={Cai, Haonan and Luo, Yuxuan and Lian, Zhouhui},
  booktitle={Proceedings of the IEEE/CVF Conference on Computer Vision and Pattern Recognition},
  pages={517--528},
  year={2026}
}

@article{lffont,
  title={Few-Shot Font Generation with Localized Style Representations and Factorization},
  author={Park, Song and Chun, Sanghyuk and Cha, Junbum and Lee, Bado and Shim, Hyunjung},
  journal={Proceedings of the AAAI Conference on Artificial Intelligence},
  volume={35},
  number={3},
  pages={2393--2402},
  year={2021},
  doi={10.1609/aaai.v35i3.16340}
}

@inproceedings{iffont,
  title={{IF-Font}: Ideographic Description Sequence-Following Font Generation},
  author={Chen, Xinping and Ke, Xiao and Guo, Wenzhong},
  volume={37},
  pages={14177--14199},
  year={2024},
  booktitle={Advances in Neural Information Processing Systems},
  doi={10.52202/079017-0454}
}

@inproceedings{deepsvg,
  title={{DeepSVG}: A Hierarchical Generative Network for Vector Graphics Animation},
  author={Carlier, Alexandre and Danelljan, Martin and Alahi, Alexandre and Timofte, Radu},
  volume={33},
  pages={16351--16361},
  year={2020},
  booktitle={Advances in Neural Information Processing Systems}
}

@inproceedings{svgvae,
  title={A Learned Representation for Scalable Vector Graphics},
  author={Lopes, Raphael Gontijo and Ha, David and Eck, Douglas and Shlens, Jonathon},
  booktitle={Proceedings of the IEEE/CVF International Conference on Computer Vision},
  pages={7930--7939},
  year={2019}
}

@article{deepvecfont,
  title={{DeepVecFont}: Synthesizing High-Quality Vector Fonts via Dual-Modality Learning},
  author={Wang, Yizhi and Lian, Zhouhui},
  journal={ACM Transactions on Graphics},
  volume={40},
  number={6},
  pages={1--15},
  year={2021},
  publisher={ACM New York, NY, USA},
  doi={10.1145/3478513.3480488}
}

@inproceedings{deepvecfontv2,
  title={{DeepVecFont-v2}: Exploiting Transformers To Synthesize Vector Fonts With Higher Quality},
  author={Wang, Yuqing and Wang, Yizhi and Yu, Longhui and Zhu, Yuesheng and Lian, Zhouhui},
  booktitle={Proceedings of the IEEE/CVF Conference on Computer Vision and Pattern Recognition},
  pages={18320--18328},
  year={2023}
}

@article{svg,
  title={Scalable Vector Graphics},
  author={Quint, Antoine},
  journal={IEEE MultiMedia},
  volume={10},
  number={3},
  pages={99--102},
  year={2003},
  publisher={IEEE},
  doi={10.1109/mmul.2003.1218261}
}

@inproceedings{vecfusion,
  title={{VecFusion}: Vector Font Generation with Diffusion},
  author={Thamizharasan, Vikas and Liu, Difan and Agarwal, Shantanu and Fisher, Matthew and Gharbi, Micha{\"e}l and Wang, Oliver and Jacobson, Alec and Kalogerakis, Evangelos},
  booktitle={Proceedings of the IEEE/CVF Conference on Computer Vision and Pattern Recognition},
  pages={7943--7952},
  year={2024}
}

@inproceedings{dualvector,
  title={{DualVector}: Unsupervised Vector Font Synthesis With Dual-Part Representation},
  author={Liu, Ying-Tian and Zhang, Zhifei and Guo, Yuan-Chen and Fisher, Matthew and Wang, Zhaowen and Zhang, Song-Hai},
  booktitle={Proceedings of the IEEE/CVF Conference on Computer Vision and Pattern Recognition},
  pages={14193--14202},
  year={2023}
}

@article{CVFont,
  title={{CVFont}: Synthesizing Chinese Vector Fonts via Deep Layout Inferring},
  author={Lian, Zhouhui and Gao, Yichen},
  volume={41},
  number={6},
  pages={212--225},
  year={2022},
  doi={10.1111/cgf.14580},
  journal={Computer Graphics Forum}
}

@inproceedings{vecglypher,
  title={{VecGlypher}: Unified Vector Glyph Generation with Language Models},
  author={Huang, Xiaoke and Gauri, Bhavul and Ng, Kam Woh and Ng, Tony and Xu, Mengmeng and Liu, Zhiheng and Ren, Weiming and An, Zhaochong and Zhou, Zijian and Qiu, Haonan and Zhou, Yuyin and He, Sen and Wang, Ziheng and Xiang, Tao and Han, Xiao},
  booktitle={Proceedings of the IEEE/CVF Conference on Computer Vision and Pattern Recognition},
  pages={24373--24383},
  year={2026}
}

@misc{vecfontllm,
  title={{VecFontLLM}: Anchor-Guided Direct Synthesis of Chinese Vector Fonts},
  author={Hao Yuan and Yuxuan Luo and Xing Chen and Zhouhui Lian},
  year={2026},
  eprint={2607.17251},
  archivePrefix={arXiv},
  primaryClass={cs.CV},
  url={https://arxiv.org/abs/2607.17251}
}

@inproceedings{supcon,
  title={Supervised Contrastive Learning},
  author={Khosla, Prannay and Teterwak, Piotr and Wang, Chen and Sarna, Aaron and Tian, Yonglong and Isola, Phillip and Maschinot, Aaron and Liu, Ce and Krishnan, Dilip},
  volume={33},
  pages={18661--18673},
  year={2020},
  booktitle={Advances in Neural Information Processing Systems}
}

@article{gan,
  title={Generative Adversarial Networks},
  author={Goodfellow, Ian and Pouget-Abadie, Jean and Mirza, Mehdi and Xu, Bing and Warde-Farley, David and Ozair, Sherjil and Courville, Aaron and Bengio, Yoshua},
  journal={Communications of the ACM},
  volume={63},
  number={11},
  pages={139--144},
  year={2020},
  publisher={ACM New York, NY, USA},
  doi={10.1145/3422622}
}

@inproceedings{diffusion,
  title={Denoising Diffusion Probabilistic Models},
  author={Ho, Jonathan and Jain, Ajay and Abbeel, Pieter},
  volume={33},
  pages={6840--6851},
  year={2020},
  booktitle={Advances in Neural Information Processing Systems}
}

@inproceedings{vae,
  title={Auto-Encoding Variational Bayes},
  author={Kingma, Diederik P and Welling, Max},
  year={2014},
  booktitle={International Conference on Learning Representations},
  url={https://arxiv.org/abs/1312.6114}
}

@article{vit,
  title={An image is worth 16x16 words: Transformers for image recognition at scale},
  author={Dosovitskiy, Alexey},
  journal={arXiv preprint arXiv:2010.11929},
  year={2020}
}

@article{deepseek,
  title={{DeepSeek-R1} incentivizes reasoning in {LLMs} through reinforcement learning},
  author={Guo, Daya and Yang, Dejian and Zhang, Haowei and Song, Junxiao and Wang, Peiyi and Zhu, Qihao and Xu, Runxin and Zhang, Ruoyu and Ma, Shirong and Bi, Xiao and others},
  journal={Nature},
  year={2025},
  volume={645},
  number={8081},
  pages={633--638},
  doi={10.1038/s41586-025-09422-z}
}

@misc{cairo,
  title={{CairoSVG}},
  author={{Kozea}},
  year={n.d.},
  howpublished={Open-source software. \url{https://cairosvg.org/}},
  url={https://cairosvg.org/},
  note={Accessed: 2026-12-03}
}

@inproceedings{starvector,
  title={{StarVector}: Generating Scalable Vector Graphics Code from Images and Text},
  author={Rodriguez, Juan A and Puri, Abhay and Agarwal, Shubham and Laradji, Issam H and Rodriguez, Pau and Rajeswar, Sai and Vazquez, David and Pal, Christopher and Pedersoli, Marco},
  booktitle={Proceedings of the Computer Vision and Pattern Recognition Conference},
  pages={16175--16186},
  year={2025}
}

@article{iconshop,
  title={{IconShop}: Text-Guided Vector Icon Synthesis with Autoregressive Transformers},
  author={Wu, Ronghuan and Su, Wanchao and Ma, Kede and Liao, Jing},
  journal={ACM Transactions on Graphics},
  volume={42},
  number={6},
  pages={1--14},
  year={2023},
  publisher={ACM New York, NY, USA},
  doi={10.1145/3618364}
}

@inproceedings{rlrf4svg,
  title={Rendering-Aware Reinforcement Learning for Vector Graphics Generation},
  author={Rodriguez, Juan and Zhang, Haotian and Puri, Abhay and Pramanik, Rishav and Feizi, Aarash and Wichmann, Pascal and Mondal, Arnab and Samsami, Mohammad R. and Awal, Rabiul and Taslakian, Perouz and Gella, Spandana and Mudumba, Sai Rajeswar and Vazquez, David and Pal, Chris and Pedersoli, Marco},
  year={2025},
  booktitle={Advances in Neural Information Processing Systems},
  pages={60496--60534},
  volume={38},
  doi={10.52202/085713-2023}
}

@inproceedings{svgen,
  title={{SVGen}: Interpretable Vector Graphics Generation with Large Language Models},
  author={Wang, Feiyu and Zhao, Zhiyuan and Liu, Yuandong and Zhang, Da and Gao, Junyu and Sun, Hao and Li, Xuelong},
  booktitle={Proceedings of the 33rd ACM International Conference on Multimedia},
  pages={9608--9617},
  year={2025},
  doi={10.1145/3746027.3755011}
}

@inproceedings{empowering,
  title={Empowering {LLMs} to Understand and Generate Complex Vector Graphics},
  author={Xing, Ximing and Hu, Juncheng and Liang, Guotao and Zhang, Jing and Xu, Dong and Yu, Qian},
  booktitle={Proceedings of the Computer Vision and Pattern Recognition Conference},
  pages={19487--19497},
  year={2025}
}

@inproceedings{omnisvg,
  title={{OmniSVG}:  A Unified Scalable Vector Graphics Generation Model},
  author={Yang, Yiying and Cheng, Wei and Chen, Sijin and Zeng, Xianfang and Yin, Fukun and Zhang, Jiaxu and Wang, Liao and Yu, Gang and Ma, Xingjun and Jiang, Yu-Gang},
  year={2025},
  booktitle={Advances in Neural Information Processing Systems},
  pages={113670--113696},
  volume={38},
  doi={10.52202/085713-3791}
}

@article{HiVG,
  title={Hierarchical {SVG} Tokenization: Learning Compact Visual Programs for Scalable Vector Graphics Modeling},
  author={Xing, Ximing and Xue, Ziteng and Li, Zhenxi and Liang, Weicong and Wang, Linqing and Yang, Zhantao and Hang, Tiankai and Yin, Zijin and Lu, Qinglin and Wang, Chunyu and others},
  journal={arXiv preprint arXiv:2604.05072},
  year={2026}
}

@article{reasonsvg,
  title={{Reason-SVG}: Enhancing Structured Reasoning for Vector Graphics Generation with Reinforcement Learning},
  author={Xing, Ximing and Xue, Ziteng and Guan, Yandong and Zhang, Jing and Xu, Dong and Yu, Qian},
  journal={arXiv preprint arXiv:2505.24499},
  year={2025}
}

@inproceedings{SemLayer,
  title={{SemLayer}: Semantic-aware Generative Segmentation and Layer Construction for Abstract Icons},
  author={Xu, Haiyang and Wu, Ronghuan and Wei, Li-Yi and Zhao, Nanxuan and Liu, Chenxi and Nguyen, Cuong and Tu, Zhuowen and Wang, Zhaowen},
  booktitle={Proceedings of the IEEE/CVF Conference on Computer Vision and Pattern Recognition},
  pages={42082--42092},
  year={2026}
}

@inproceedings{introsvg,
  title={{IntroSVG}: Learning from Rendering Feedback for Text-to-{SVG} Generation via an Introspective Generator-Critic Framework},
  author={Wang, Feiyu and Yang, Jiayuan and Zhao, Zhiyuan and Zhang, Da and Li, Bingyu and Liu, Peng and Gao, Junyu},
  booktitle={Proceedings of the IEEE/CVF Conference on Computer Vision and Pattern Recognition},
  pages={615--625},
  year={2026}
}

@inproceedings{internsvg,
  title={{InternSVG}: Towards Unified {SVG} Tasks with Multimodal Large Language Models},
  author={Wang, Haomin and Yin, Jinhui and Wei, Qi and Zeng, Wenguang and Gu, Lixin and Ye, Shenglong and Gao, Zhangwei and Wang, Yaohui and Zhang, Yanting and Li, Yuanqi and Guo, Yanwen and Wang, Wenhai and Chen, Kai and Qiao, Yu and Zhang, Hongjie},
  year={2026},
  booktitle={International Conference on Learning Representations},
  pages={38649--38705}
}

@article{robosvg,
  title={{RoboSVG}: A Unified Framework for Interactive {SVG} Generation with Multi-modal Guidance},
  author={Wang, Jiuniu and Zhang, Gongjie and Qian, Quanhao and Gao, Junlong and Zhao, Deli and Xu, Ran},
  journal={arXiv preprint arXiv:2510.22684},
  year={2025}
}

@inproceedings{svgthinker,
  title={{SVGThinker}: Instruction-Aligned and Reasoning-Driven Text-to-{SVG} Generation},
  author={Chen, Hanqi and Zhao, Zhongyin and Chen, Ye and Liang, Zhujin and Ni, Bingbing},
  booktitle={Proceedings of the 33rd ACM International Conference on Multimedia},
  pages={11004--11012},
  year={2025},
  doi={10.1145/3746027.3755392}
}

@article{janus,
  title={{Janus-Pro}: Unified Multimodal Understanding and Generation with Data and Model Scaling},
  author={Chen, Xiaokang and Wu, Zhiyu and Liu, Xingchao and Pan, Zizheng and Liu, Wen and Xie, Zhenda and Yu, Xingkai and Ruan, Chong},
  journal={arXiv preprint arXiv:2501.17811},
  year={2025}
}

@article{chameleon,
  title={{Chameleon}: Mixed-Modal Early-Fusion Foundation Models},
  author={{Chameleon Team}},
  journal={arXiv preprint arXiv:2405.09818},
  year={2024}
}

@article{X-omni,
  title={{X-Omni}: Reinforcement Learning Makes Discrete Autoregressive Image Generative Models Great Again},
  author={Geng, Zigang and Wang, Yibing and Ma, Yeyao and Li, Chen and Rao, Yongming and Gu, Shuyang and Zhong, Zhao and Lu, Qinglin and Hu, Han and Zhang, Xiaosong and others},
  journal={arXiv preprint arXiv:2507.22058},
  year={2025}
}

@inproceedings{mindomni,
  title={{MindOmni}: Unleashing Reasoning Generation in Vision Language Models with {RGPO}},
  author={Xiao, Yicheng and Song, Lin and Chen, Yukang and Luo, Yingmin and Chen, Yuxin and Gan, Yukang and Huang, Wei and Li, Xiu and Qi, Xiaojuan and Shan, Ying},
  volume={38},
  pages={88786--88810},
  year={2025},
  booktitle={Advances in Neural Information Processing Systems},
  doi={10.52202/085713-2969}
}

@article{mogao,
  title={{Mogao}: An Omni Foundation Model for Interleaved Multi-Modal Generation},
  author={Liao, Chao and Liu, Liyang and Wang, Xun and Luo, Zhengxiong and Zhang, Xinyu and Zhao, Wenliang and Wu, Jie and Li, Liang and Tian, Zhi and Huang, Weilin},
  journal={arXiv preprint arXiv:2505.05472},
  year={2025}
}

@article{yolo26,
  title={{YOLO26}: Key Architectural Enhancements and Performance Benchmarking for Real-Time Object Detection},
  author={Sapkota, Ranjan and Cheppally, Rahul Harsha and Sharda, Ajay and Karkee, Manoj},
  journal={arXiv preprint arXiv:2509.25164},
  year={2025}
}

@inproceedings{fid,
  title={{GANs} Trained by a Two Time-Scale Update Rule Converge to a Local Nash Equilibrium},
  author={Heusel, Martin and Ramsauer, Hubert and Unterthiner, Thomas and Nessler, Bernhard and Hochreiter, Sepp},
  volume={30},
  year={2017},
  booktitle={Advances in Neural Information Processing Systems}
}

@inproceedings{lpips,
  title={The Unreasonable Effectiveness of Deep Features as a Perceptual Metric},
  author={Zhang, Richard and Isola, Phillip and Efros, Alexei A. and Shechtman, Eli and Wang, Oliver},
  booktitle={Proceedings of the IEEE Conference on Computer Vision and Pattern Recognition},
  pages={586--595},
  year={2018}
}

@article{ssim,
  title={Image Quality Assessment: From Error Visibility to Structural Similarity},
  author={Wang, Zhou and Bovik, Alan C and Sheikh, Hamid R and Simoncelli, Eero P},
  journal={IEEE Transactions on Image Processing},
  volume={13},
  number={4},
  pages={600--612},
  year={2004},
  publisher={IEEE},
  doi={10.1109/tip.2003.819861}
}

@article{paddleocr,
  title={{PaddleOCR-VL}: Boosting Multilingual Document Parsing via a 0.9B Ultra-Compact Vision-Language Model},
  author={Cui, Cheng and Sun, Ting and Liang, Suyin and Gao, Tingquan and Zhang, Zelun and Liu, Jiaxuan and Wang, Xueqing and Zhou, Changda and Liu, Hongen and Lin, Manhui and others},
  journal={arXiv preprint arXiv:2510.14528},
  year={2025}
}

@misc{vtracer,
  author       = {{VisionCortex}},
  title        = {{VTracer}: Raster to Vector Graphics Converter},
  year         = {n.d.},
  howpublished = {Open-source software. \url{https://github.com/visioncortex/vtracer}},
  url          = {https://github.com/visioncortex/vtracer},
  note         = {Accessed: 2026-12-03}
}

@misc{team2026qwen3,
  title={{Qwen3.5}: Towards Native Multimodal Agents},
  author={{Qwen Team}},
  year={2026},
  howpublished={\url{https://qwen.ai/blog?id=qwen3.5}},
  url={https://qwen.ai/blog?id=qwen3.5}
}

\clearpage

\begin{center}
{\LARGE \textbf{Supplementary Material}}
\end{center}

\appendix

\setcounter{secnumdepth}{2}
\setcounter{page}{1}
\setcounter{section}{0}
\setcounter{figure}{0}
\setcounter{table}{0}
\renewcommand\thesection{\Alph{section}}
\renewcommand{\thetable}{S\arabic{table}}    
\renewcommand{\thefigure}{S\arabic{figure}}  
\numberwithin{equation}{section}

\paragraph{Overview.}
This supplementary material provides additional motivation, methodological details, and experiments for Component-SVG and CompVecFont.
The remainder of the supplementary material is organized as follows:

\begin{itemize}
    \setlength{\itemsep}{0.15em}
    \setlength{\topsep}{0.3em}
    \setlength{\parsep}{0pt}

    \item \textbf{Section~\ref{app:observation}} analyzes contour ambiguity in whole-glyph SVGs and motivates the proposed component-level representation.

    \item \textbf{Section~\ref{app:decomposition}} details component-aware SVG decomposition, including segment assignment, unassigned-segment filling, and directed contour reconstruction.

    \item \textbf{Section~\ref{app:filtering}} describes the component-level and raster-consistency checks used to filter automatically constructed Component-SVGs.

    \item \textbf{Section~\ref{app:tokenization}} presents Component-SVG tokenization and serialization, including coordinate quantization and deterministic ordering.

    \item \textbf{Section~\ref{app:training}} provides training details for the component mask predictor and the unified raster-vector model.

    \item \textbf{Section~\ref{app:component_analysis}} evaluates the reliability of component mask prediction and Component-SVG construction.

    \item \textbf{Section~\ref{app:additional_experiments}} presents additional analyses, including component complexity, qualitative comparisons, simple reference glyphs, style interpolation, vectorization quality, raster--SVG consistency, and font-specific fine-tuning.

    \item \textbf{Section~\ref{app:failure}} discusses representative failure cases and current limitations.
\end{itemize}

\begin{figure}[h]
  \centering
    \includegraphics[width=1.0\linewidth]{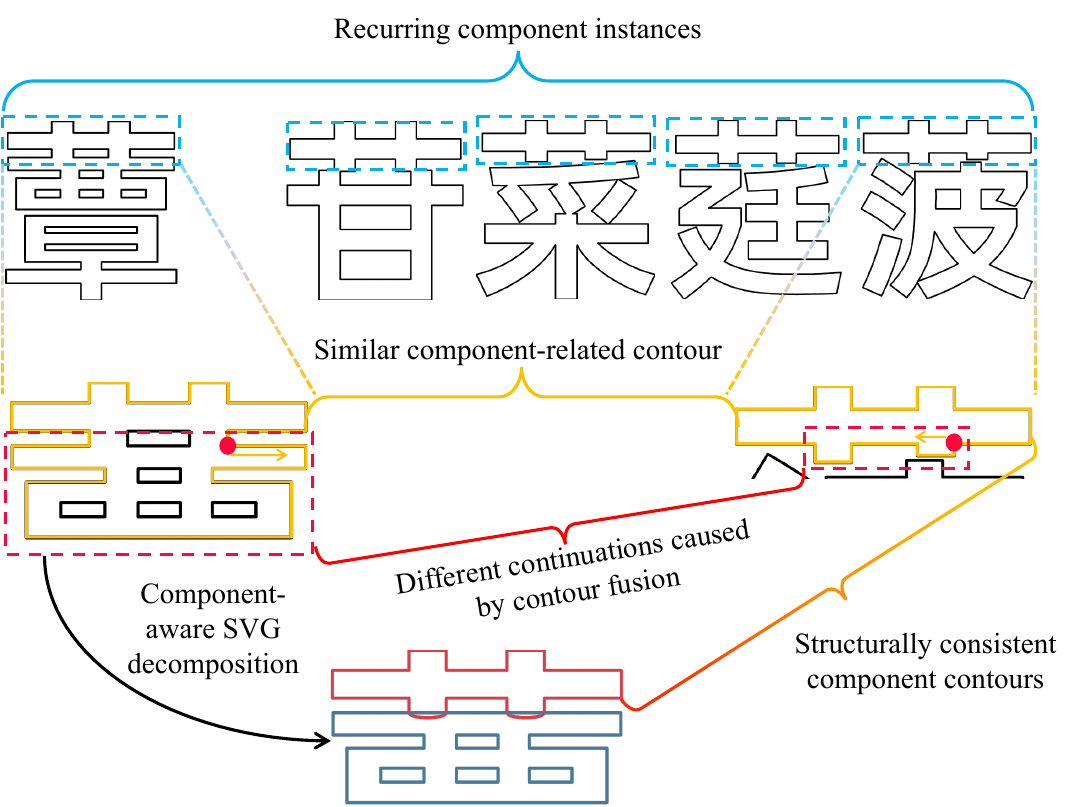}
    \caption{
    Motivation for component-aware SVG decomposition.
    Blue dashed boxes mark instances of the same component category across different Chinese characters.
    In whole-glyph SVGs, touching or overlapping components may be merged into a single contour.
    At the red points, similar component-related contour prefixes can therefore have different ground-truth continuations, as indicated by the orange arrows: one follows the current component boundary, while another enters a neighboring component.
    Such inconsistent continuation targets make autoregressive contour generation ambiguous.
    Our decomposition splits cross-component contours and completes missing boundaries, producing closed Component-SVG contours with explicit component ownership and structurally consistent representations.
    }
  \label{fig:contour_ambiguity}
\end{figure}

\section{Contour Ambiguity in Whole-Glyph SVGs}
\label{app:observation}
Chinese characters contain many recurring components, and instances of the same component category usually exhibit similar local structures across different characters.
However, conventional whole-glyph SVGs organize contours according to connected glyph regions rather than component boundaries.
When neighboring components touch or overlap, their boundaries may merge into a single closed contour that spans multiple components.

Figure~\ref{fig:contour_ambiguity} illustrates this ambiguity using instances of the same component category.
The blue dashed boxes indicate recurring component regions with similar structures.
In most cases, the component-related contour continues along the boundary of the current component.
In a merged case, however, the same type of contour prefix may continue into a neighboring component.
Consequently, at similar local positions marked by the red points, the ground-truth next segment may follow different directions.
This creates inconsistent supervision for autoregressive SVG generation: similar contour prefixes can correspond to different continuation targets depending on whether component boundaries are fused.

Component-aware SVG decomposition addresses this problem by splitting cross-component contours and completing the missing component boundaries.
The resulting Component-SVG assigns closed contours to explicit component instances.
Therefore, recurring components are represented by structurally aligned contour sets rather than contours mixed with neighboring components.
This explicit correspondence between components and contours reduces continuation ambiguity and provides more consistent structural patterns for vector generation.

\section{Details of Component-aware SVG Decomposition}
\label{app:decomposition}

\begin{figure*}[!t]
  \centering
    \includegraphics[width=1.0\linewidth]{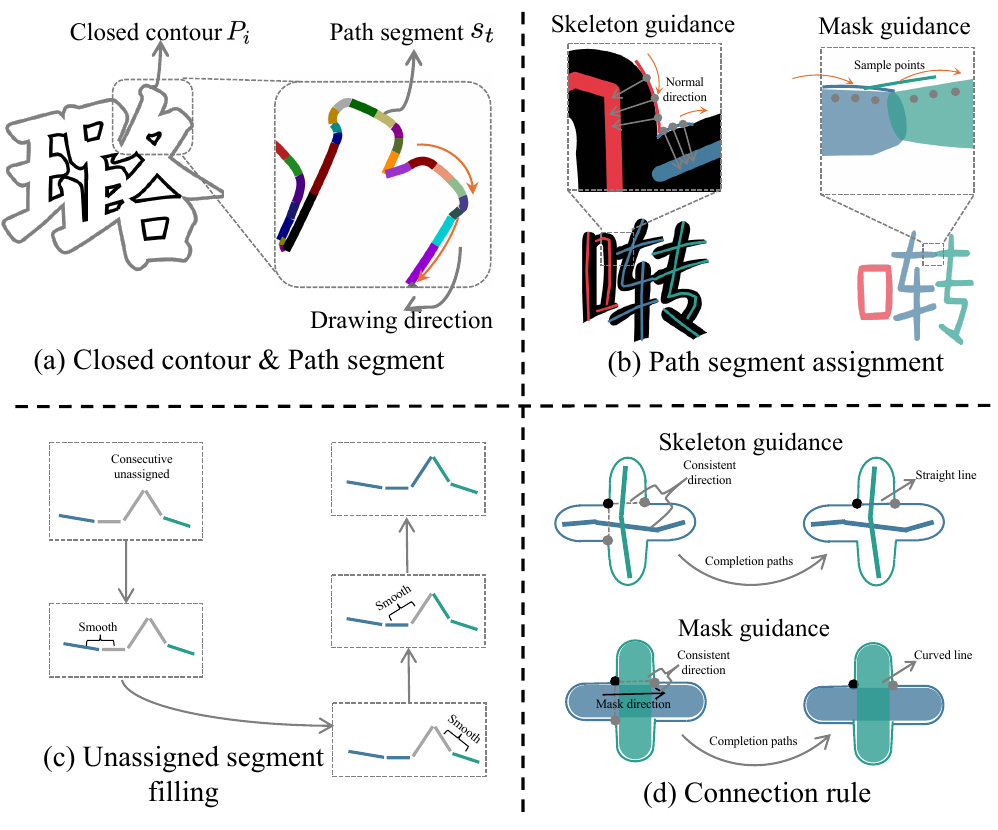}
    \caption{
    Illustration of component contour decomposition.
    (a) A whole-glyph contour \(P_i\) is decomposed into directed SVG path segments \(s_t\).
    (b) Each path segment is assigned to a component using either skeleton guidance, based on inner-side samples and visible skeleton directions, or mask guidance, based on the component masks covering most inner-side samples.
    (c) Consecutive unassigned segments are filled from both ends by choosing the smoother continuation.
    (d) Directed curve groups are iteratively connected from end points to start points according to endpoint distance and directional consistency. Skeleton guidance uses the direction to the nearest skeleton point with straight completion paths, while mask guidance uses the local mask-boundary direction with smooth curved paths.
    }
  \label{fig:component_decomposition}
\end{figure*}

This section describes how we construct closed component contours from a whole-glyph SVG.
The input is a whole-glyph SVG \(G^w\) and component guidance \(\mathcal{H}\).
The guidance can be manual skeleton point sequences or predicted component masks.
The output is a Component-SVG \(G^c\), where each component instance has its own closed contours.
Figure~\ref{fig:component_decomposition} illustrates the main steps of the component contour decomposition procedure.

We first parse the whole-glyph SVG into closed glyph contours.
Each closed contour is further decomposed into directed path segments, as illustrated in Figure~\ref{fig:component_decomposition} (a).
A path segment corresponds to one SVG path command, such as a cubic Bézier command \texttt{<C>}.
The direction of a path segment follows the drawing order in the SVG.
This direction is important during reconstruction, because an open curve can only be connected from its end point to the start point of another open curve.

\begin{algorithm}[t]
\caption{Component Contour Decomposition}
\label{alg:component_decomposition}
\begin{algorithmic}[1]
\REQUIRE whole-glyph SVG \(G^w\), component guidance \(\mathcal{H}\)
\ENSURE Component-SVG \(G^c\)

\STATE Parse \(G^w\) into closed glyph contours \(\mathcal{P}=\{P_1,\ldots,P_N\}\).
\STATE Initialize an empty curve-group set \(\mathcal{S}_k\) for each component instance \(k\).

\FOR{each closed glyph contour \(P_i \in \mathcal{P}\)}
    \STATE Decompose \(P_i\) into directed path segments \(\{s_1,\ldots,s_T\}\).
    
    \FOR{each directed path segment \(s_t\)}
        \STATE Assign a component id \(a_t\) to \(s_t\) using \(\mathcal{H}\).
        \IF{no valid component id is found}
            \STATE Mark \(s_t\) as unassigned.
        \ENDIF
    \ENDFOR
    
    \STATE Fill each consecutive unassigned segment run by smoothness-based propagation.
    \STATE Split \(P_i\) into directed curve groups by consecutive segments with the same component id.
    
    \FOR{each directed curve group \(S\)}
        \STATE Let \(k\) be the component id of \(S\).
        \STATE Add \(S\) to \(\mathcal{S}_k\).
    \ENDFOR
\ENDFOR

\FOR{each component instance \(k\)}
    \STATE Reconstruct closed component contours \(\mathcal{C}_k\) from \(\mathcal{S}_k\) using Algorithm~\ref{alg:directed_reconstruction}.
\ENDFOR

\STATE Assemble \(G^c=\{(a_k,\mathcal{C}_k)\}_k\).
\RETURN \(G^c\)
\end{algorithmic}
\end{algorithm}

The decomposition has three main stages:
\begin{itemize}
    \item \textbf{Segment assignment.} Each path segment is assigned to a component instance using the component guidance.
    \item \textbf{Unassigned segment filling.} Unassigned segments are filled by a smoothness-based propagation rule.
    \item \textbf{Contour reconstruction.} Segments with the same component id are grouped into directed curve groups and reconstructed into closed component contours.
\end{itemize}
Algorithm~\ref{alg:component_decomposition} summarizes the full procedure.

\subsection{Path segment assignment.}
Each directed path segment is assigned to a component instance using either skeleton or mask guidance, as shown in Figure~\ref{fig:component_decomposition} (b).

For mask guidance, we sample points near the inner side of the path segment.
The inner side is determined by the drawing direction of the closed contour.
In our SVG convention, the right-hand side of the directed segment corresponds to the inner side of the filled region.
We count how many samples fall into each component mask and assign the segment to the component with the largest count.
If the samples do not support any component, the segment is marked as unassigned.

For skeleton guidance, we first interpolate points on the skeleton point sequence.
Each skeleton segment is extended along its normal direction to form local search segments.
For each path segment, we sample three points near its inner side.
For each sampled point, we search for the nearest visible skeleton segment inside the glyph.
The connection between the sampled point and the skeleton segment must not cross the glyph contour.
The component id of the path segment is determined by majority voting over the three sampled points.
If no valid skeleton segment is found, the path segment is marked as unassigned.

\subsection{Unassigned segment filling.}
After initial assignment, a closed glyph contour may contain consecutive unassigned path segments.
As shown in Figure~\ref{fig:component_decomposition} (c), we fill each unassigned run from its two ends by selecting the locally smoother continuation.
We process each maximal unassigned run independently.
At each step, we compare the smoothness of assigning the current unassigned segment to the left assigned side or to the right assigned side.
The smoothness is measured by the angle between the current segment and the neighboring assigned segment.
The side with the smoother transition is selected, and the segment receives the component id from that side.
The process moves inward and repeats until all path segments in the run are assigned.

\begin{algorithm}[t]
\caption{Directed Component Contour Reconstruction}
\label{alg:directed_reconstruction}
\begin{algorithmic}[1]
\REQUIRE directed curve groups \(\mathcal{S}\) of one component instance, component guidance \(\mathcal{H}\)
\ENSURE closed component contours \(\mathcal{C}\)

\STATE Initialize \(\mathcal{C}\leftarrow \emptyset\).
\STATE Initialize the open group set with all groups in \(\mathcal{S}\).

\WHILE{the open group set is not empty}
    \STATE Select an open curve group \(S_a\) with end point \(e_a\).
    \STATE Collect candidate groups whose start points can be connected to \(e_a\).
    \STATE Select the candidate \(S_b\) with the best direction consistency score under \(\mathcal{H}\).
    \STATE Add a completion path from the end point of \(S_a\) to the start point of \(S_b\).
    \STATE Merge \(S_a\), the completion path, and \(S_b\) into a new directed curve group \(S_{ab}\).
    \STATE Remove \(S_a\) and \(S_b\) from the open group set.
    
    \IF{\(S_{ab}\) is closed}
        \STATE Add \(S_{ab}\) to \(\mathcal{C}\).
    \ELSE
        \STATE Add \(S_{ab}\) back to the open group set.
    \ENDIF
\ENDWHILE

\RETURN \(\mathcal{C}\)
\end{algorithmic}
\end{algorithm}

\subsection{Directed component contour reconstruction.}
After all path segments are assigned, consecutive segments with the same component id are grouped into directed curve groups.
These groups are iteratively connected from an end point to a start point, as illustrated in Figure~\ref{fig:component_decomposition} (d).
Candidate connections are evaluated by both endpoint distance and directional consistency.
For skeleton guidance, the connection direction is compared with the direction to the nearest skeleton point, and the selected endpoints are connected by a straight line.
For mask guidance, the connection direction is compared with the local mask-boundary direction, and the selected endpoints are connected by a smooth curve.

For each component instance, we collect its directed curve groups and reconstruct closed component contours.
The reconstruction is an iterative merging process.
Each open curve group has a start point and an end point.
Because the SVG path segments are directed, only the end point of one curve group can be connected to the start point of another curve group.
After one valid connection is added, the two groups are merged into a longer directed curve group.
If the merged group becomes closed, it is saved as a component contour.
Otherwise, it remains in the open group set and continues to be connected.
Algorithm~\ref{alg:directed_reconstruction} summarizes this iterative reconstruction procedure.

\subsection{Connection rule.}
Candidate endpoint pairs are evaluated by both their distance and directional consistency.
For mask-based decomposition, the direction is compared with the local boundary direction of the component mask, and the selected endpoints are connected by a smooth curve.
For skeleton-based decomposition, the direction is compared with that from the endpoint to the nearest skeleton point, and the selected endpoints are connected by a straight line.

The two settings use different completion paths because their outputs serve different purposes.
Skeleton-guided decomposition is used to build seed data for training the component mask predictor, where neighboring components should be clearly separated.
We therefore use straight completion paths.
Mask-guided decomposition is used to build Component-SVGs for training the generation model, where overlapping component contours are allowed if the rasterized glyph remains correct.
We therefore use smooth curved completion paths.

\section{Filtering Rules for Component-SVG Data}
\label{app:filtering}

We apply two types of checks to filter errors in automatically constructed Component-SVGs.
The first checks the predicted component labels and masks.
The second checks whether contour decomposition preserves the original glyph shape.

\subsection{Component prediction checks.}
We first compare the predicted component labels with the expected component labels of the character.
A glyph is removed if a component label is missing or an unexpected label is predicted.

We further use the manually annotated seed masks to build a spatial prior for each component.
For a character \(c\), let \(N_c(\mathbf{x},a)\) be the number of seed masks in which pixel \(\mathbf{x}\) belongs to component category \(a\).
The component probability at this pixel is defined as
\begin{equation}
p_c(a\mid\mathbf{x})
=
\frac{N_c(\mathbf{x},a)}
{\sum_{a'}N_c(\mathbf{x},a')}.
\label{eq:component_spatial_prior}
\end{equation}
This produces a component probability map from the accurately annotated seed data.

For a predicted component mask \(\hat{M}_j\) with component label \(\hat{a}_j\), 
we compute the average spatial log-likelihood score as

\begin{equation}
s_j
=
\frac{1}{|\hat{M}_j|}
\sum_{\mathbf{x}\in\hat{M}_j}
\log p_c(\hat{a}_j|\mathbf{x}),
\label{eq:component_mask_likelihood}
\end{equation}

where \(p_c(\hat{a}_j|\mathbf{x})\) denotes the predicted probability of component category \(\hat{a}_j\) at pixel location \(\mathbf{x}\).
For each glyph, we compute the average score over all predicted components:
\begin{equation}
S
=
\frac{1}{N}
\sum_{j=1}^{N}s_j,
\label{eq:glyph_mask_likelihood}
\end{equation}
where \(N\) is the number of predicted component instances.
The glyph is removed if \(S\) is lower than a threshold \(\tau_{\mathrm{mask}}\).

\subsection{Raster consistency check.}
After contour decomposition and completion, we render both the whole-glyph SVG \(G^w\) and the resulting Component-SVG \(G^c\) as black-and-white glyph images.
Although their contour structures may differ, their rasterized glyph shapes should remain consistent.
We compute the normalized L1 difference as
\begin{equation}
d_{\mathrm{ras}}
=
\frac{1}{HW}
\left\|
R(G^w)-R(G^c)
\right\|_1,
\label{eq:raster_consistency}
\end{equation}
where \(R(\cdot)\) denotes SVG rasterization, and \(H\) and \(W\) are the image height and width.
The result is removed if \(d_{\mathrm{ras}}>\tau_{\mathrm{ras}}\).
This check mainly filters errors introduced by incorrect contour completion.

Only Component-SVGs that pass all checks are retained.

\section{Component-SVG Tokenization and Serialization}
\label{app:tokenization}

This section provides additional details of the Component-SVG serialization.
We first normalize the coordinate values and the drawing order.
The normalized Component-SVG is then converted into a token sequence.

\subsection{Coordinate quantization.}
All coordinate values are mapped to integers in the range \([0,511]\).
Each integer \(q\) is represented by a dedicated special token
\texttt{<\(q\)>}, where \(q\in[0,511]\).
Thus, a coordinate value is represented by one token instead of being split by the original text tokenizer.

\subsection{Deterministic ordering.}
We use the following rules to obtain a deterministic Component-SVG sequence:
\begin{itemize}
    \item \textbf{Contour start point.}
    For each closed contour, we select the point with the smallest lexicographic \((x,y)\) coordinate as its drawing start point.

    \item \textbf{Contour order.}
    When a component instance contains multiple closed contours, we sort them by the lexicographic order of their start points.

    \item \textbf{Component order.}
    Component instances are arranged according to the order in which they appear when writing the Chinese character.
\end{itemize}

In the unified raster-vector sequence, the model first generates the complete
component-colored glyph image token sequence, followed by the Component-SVG
token sequence. Within the vector sequence, component instances follow the
fixed writing-based order above, which is specified for each character
independently of the predicted segmentation.

\subsection{Component-SVG serialization.}
After deterministic ordering, we serialize the Component-SVG one component at a time.
The \(j\)-th component instance is represented as
\[
\begin{aligned}
&a_j\;\texttt{<component>}\\
&\quad\mathcal{S}(P_{j,1})\;\cdots\;\mathcal{S}(P_{j,M_j})\\
&\texttt{</component>},
\end{aligned}
\]
where \(a_j\) is the component ID and
\(\mathcal{S} (P_{j,m})\) is the token sequence of a closed contour.
The component ID is encoded by the original text tokenizer.
The component tags, path commands, and coordinates are represented by special tokens.

We use four path command tokens:
\[
\begin{aligned}
\texttt{<M>}\;&\langle x\rangle\;\langle y\rangle,\\
\texttt{<L>}\;&\langle x\rangle\;\langle y\rangle,\\
\texttt{<C>}\;&
\langle x_1\rangle\;\langle y_1\rangle\;
\langle x_2\rangle\;\langle y_2\rangle\;
\langle x\rangle\;\langle y\rangle,\\
\texttt{<Z>}\;&.
\end{aligned}
\]
Here, \(\langle x\rangle\) denotes the special token corresponding to a
quantized coordinate value in \([0,511]\).
Each closed contour starts with \texttt{<M>} and ends with
\texttt{<Z>}.
Multiple contours of the same component are placed consecutively inside
one pair of component tags.
The component sequences are then concatenated according to the order in
which the components appear when writing the character.

\paragraph{Token overhead.}
We paired whole-glyph SVG and Component-SVG training targets by font and character and counted each serialized SVG symbol as one token, including each component ID and its opening and closing tags. We excluded the prompt, image tokens, and shared SVG wrapper. Across matched pairs, Component-SVG added 17.23 tokens per glyph on average, a 5.46\% increase relative to the total whole-glyph token count. This difference includes component tags and changes in contour geometry from splitting and completing boundaries.

\begin{table}[!t]
    \centering
    \begin{tabular}{lc}
    \toprule
    Configuration & Value \\
    \midrule
    Model & YOLO26-L segmentation model \\
    Input resolution & $640\times640$ \\
    Epochs & 20 \\
    GPUs & 6 \\
    Batch size & 54 \\
    Optimizer & Default YOLO training setting \\
    \bottomrule
    \end{tabular}
    \caption{Training configuration of the component mask predictor.}
  \label{tab:mask_training}
\end{table}

\section{Training Details}
\label{app:training}

\subsection{Training details of mask predictor}
To extend Component-SVG construction from manually annotated fonts to large-scale font collections, we trained a component segmentation model to predict component regions from glyph images.
We trained a YOLO26-L segmentation model initialized from a pretrained model. The model takes rendered glyph images as input and predicts pixel-level component masks together with component category labels.
The training data are constructed from approximately 399,017 annotated component instances, where component masks are derived from skeleton-based component annotations.
The model was trained for 20 epochs with an input resolution of \(640\times640\). We used six NVIDIA RTX 4080 GPUs with a batch size of 54. The detailed training configuration is summarized in Table~\ref{tab:mask_training}.

\subsection{Training Details of Our Model}
\paragraph{Progressive training.}
To enable image tokens to provide effective visual guidance for Component-SVG generation, we adopted a progressive training strategy.
First, we trained the model to generate glyph images using 775 characters covering the most common Chinese components.
This stage allows image tokens to learn reliable representations of glyph appearance and font style.
Second, we trained the model to generate whole-glyph SVGs using the same character set, without Component-SVG supervision, to establish vector generation capability.
Finally, we replaced glyph image tokens with component image tokens and trained the model for Component-SVG generation.

\paragraph{Large-scale training.}
We further scaled training to 6,763 characters.
After filtering unreliable decompositions, the final corpus contains approximately six million valid Component-SVG samples.
Although this corpus is smaller than the original whole-glyph SVG dataset, the model benefits from the previous progressive training stages, which provide strong initialization for structured vector generation.

\paragraph{Style references at inference.}
CompVecFont takes an image of the target character as its content input. Its test configuration samples 10 style glyphs with replacement from the target font.
For MX-Font, CG-GAN, NTF, GAR-Font, FontDiffuser, and VecFontLLM, we randomly select style references according to each method's default reference count.
The vectorized FontDiffuser baseline applies VTracer to the same generated raster glyphs and thus uses the same references as FontDiffuser.
For Qwen3.5, a text prompt specifies the target character, and the visual encoder receives the style-reference images.

\paragraph{Evaluation on fonts studied by CVFont.}
We omit CVFont~\cite{CVFont} from the main comparison because its published setup uses 775 predefined characters from the target font to extract components, whereas CompVecFont samples 10 style glyphs.
We evaluated one CompVecFont checkpoint on six fonts studied by CVFont.
We evaluated all 6,763 characters per font, including the 775 characters in CVFont's input set.
Across 40,578 font--character pairs, mean foreground IoU was 45.10\%, averaged first over glyphs and then over fonts. We measured overlap between the predicted and reference glyphs at their original positions, treating pixels with grayscale values below 128 as foreground. The 132 outputs that failed to render each received an IoU of zero.

\paragraph{Ablation training setup.}
All variants in the SVG-target and image-token ablation use the same font--character pairs with valid Component-SVG counterparts.
Whole-glyph SVG variants are initialized from the second progressive-training stage, whereas Component-SVG variants are initialized from the final stage.
After initialization, all variants are trained for two epochs on these matched samples, with identical optimization-step counts and their respective prediction targets.

\paragraph{Rendering and vectorization software.}
We rasterize SVGs using CairoSVG's
\texttt{svg2png} function with a white background.
For glyph-path rendering, we use black fill and a black stroke of width 1
in SVG coordinate units.
For FontDiffuser vectorization, we use VTracer 0.6.4.

\begin{figure}[!t]
  \centering
    \includegraphics[width=1.0\linewidth]{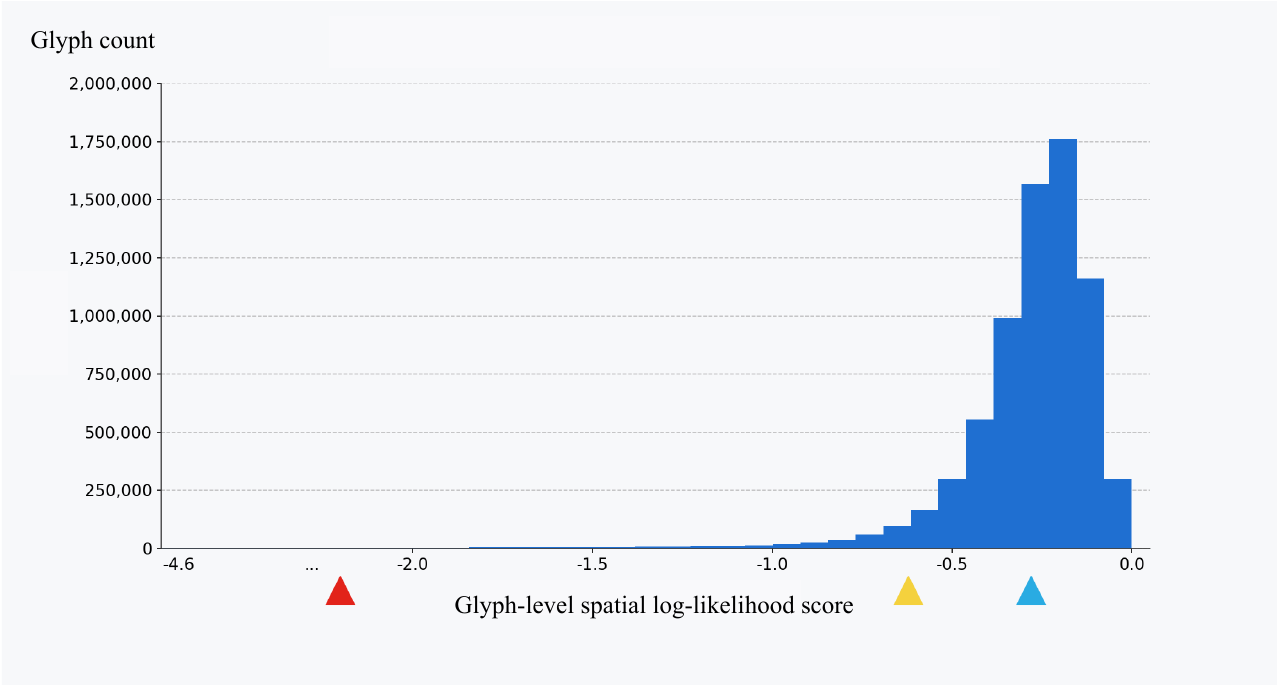}
    \caption{
    Distribution of glyph-level spatial log-likelihood scores for component mask predictions.
    Colored triangles indicate representative glyphs with different score levels, and their corresponding predicted component masks are visualized for qualitative analysis.
    The score effectively reflects the reliability of component-level predictions, with lower scores indicating more uncertain decomposition cases.
    }
  \label{fig:mask_score_distribution}
\end{figure}

\begin{figure*}[!t]
  \centering
    \includegraphics[width=1.0\linewidth]{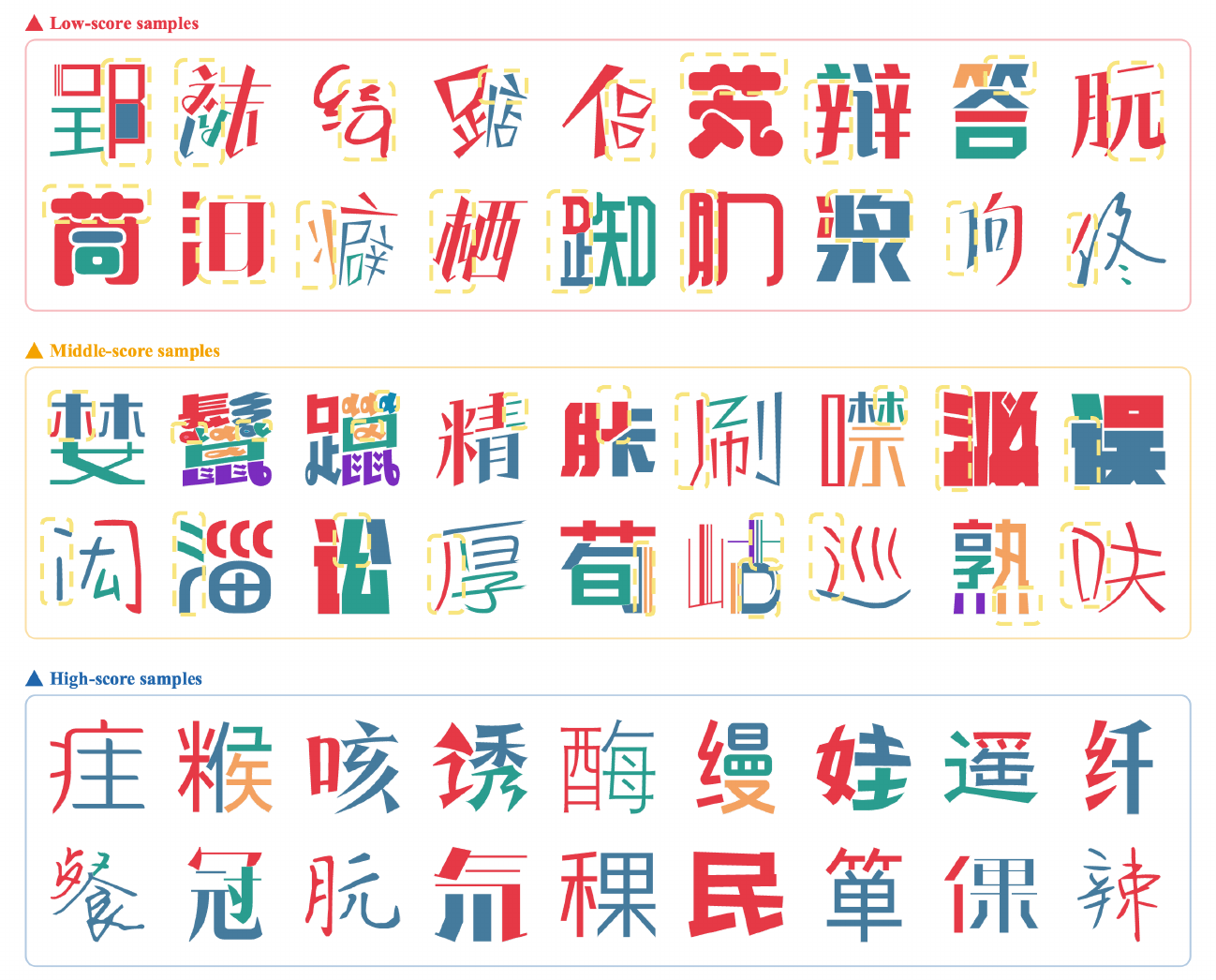}
    \caption{
    Qualitative examples of component mask prediction at different score levels.
    The predicted component masks are grouped into low-score, middle-score, and high-score samples according to the glyph spatial log-likelihood score.
    Yellow dashed boxes highlight incorrectly predicted components.
    Low-score samples mainly contain incorrect component assignments, while high-score samples show more accurate and complete component predictions.
    }
  \label{fig:mask_score_cases}
\end{figure*}

\begin{figure*}[p]
  \centering
    \includegraphics[width=0.82443\linewidth]{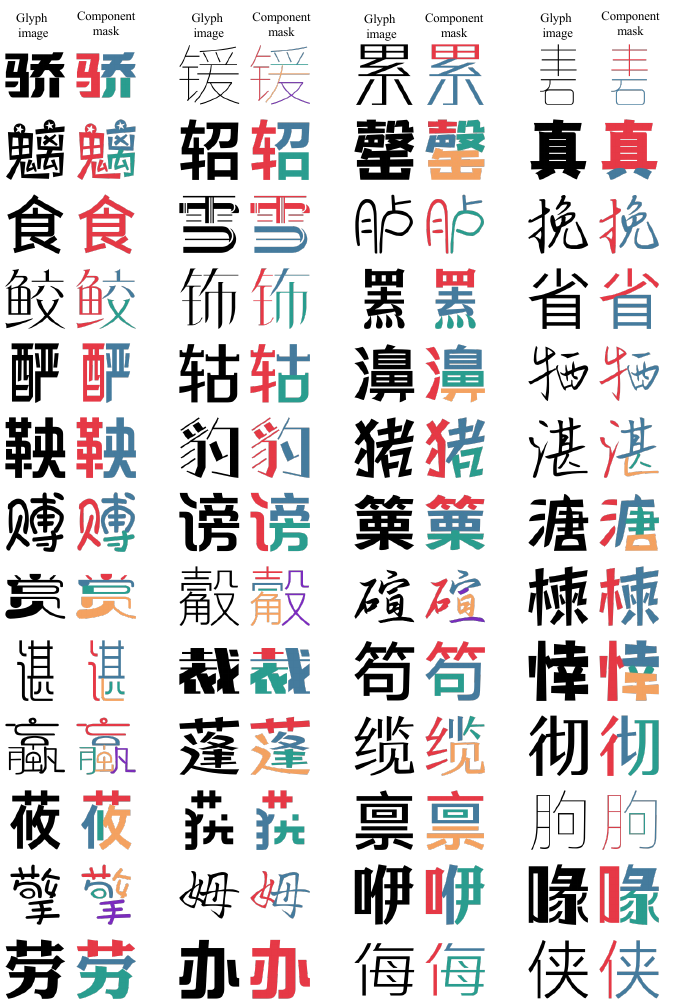}
    \caption{
    Visualization of predicted component masks.
    Given glyph images, the component mask predictor identifies component regions.
    Different colors indicate different predicted component instances.
    }
  \label{fig:mask_prediction}
\end{figure*}

\section{Component-SVG Construction Analysis}
\label{app:component_analysis}

\subsection{Validation of Component Mask Reliability}
To evaluate whether the proposed spatial log-likelihood score can reflect the reliability of component mask predictions, we analyze its distribution over the constructed glyph dataset.
As shown in Figure~\ref{fig:mask_score_distribution}, most glyphs achieve high spatial log-likelihood scores, indicating that the predicted component categories are generally consistent with their spatial regions.
Low-score cases usually correspond to unreliable component predictions, while high-score cases exhibit more consistent component masks.

Figure~\ref{fig:mask_score_cases} presents qualitative component mask predictions at different score levels.
Yellow dashed boxes mark incorrectly predicted components.
Low-score samples that often suffer from wrong component assignment will be filtered, whereas high-score samples are generally accurate and complete.
This result shows that the glyph spatial log-likelihood score is effective for measuring the reliability of component mask predictions.

\subsection{Visualization of Predicted Component Masks}
We visualize representative component mask predictions in Figure~\ref{fig:mask_prediction}.
The predicted masks generally align with the semantic component regions of Chinese glyphs and provide effective spatial guidance for component-aware SVG decomposition.
Errors mainly occur in characters with highly connected strokes, ambiguous component boundaries, or incomplete component predictions, and such cases are filtered by the strategy described in Appendix~\ref{app:filtering}.

\begin{figure*}[!t]
  \centering
    \includegraphics[width=1.0\linewidth]{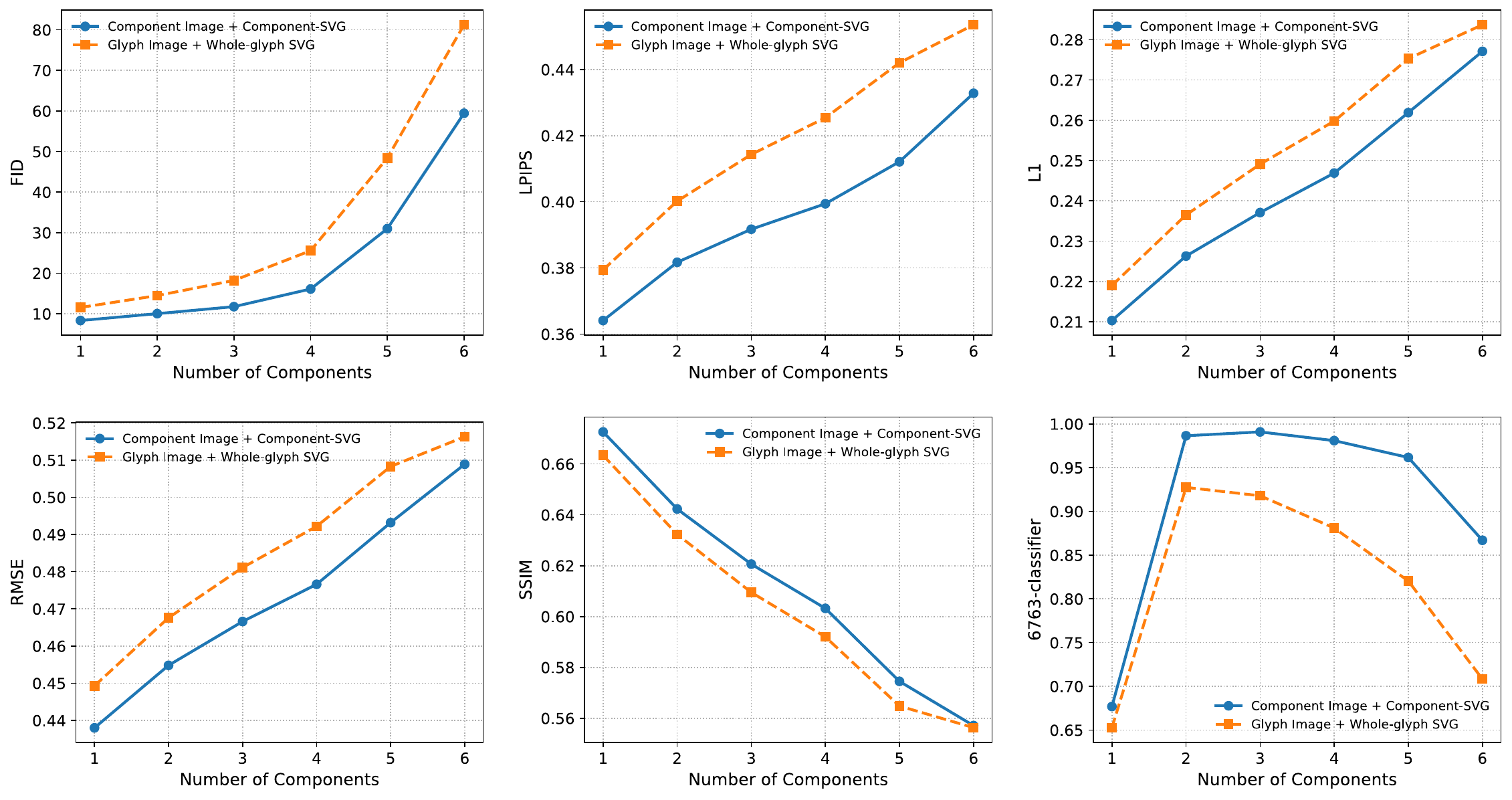}
    \caption{
    Impact of component complexity on Chinese glyph generation.
    Characters are grouped according to the number of components.
    We compare Component Image + Component-SVG with Glyph Image + Whole-glyph SVG using visual quality metrics and OCR accuracy.
    The component-aware representation consistently improves generation quality, especially for glyphs with larger numbers of components.
    }
  \label{fig:component_complexity}
\end{figure*}
\begin{figure*}[t]
  \centering
    \includegraphics[width=0.85985\linewidth]{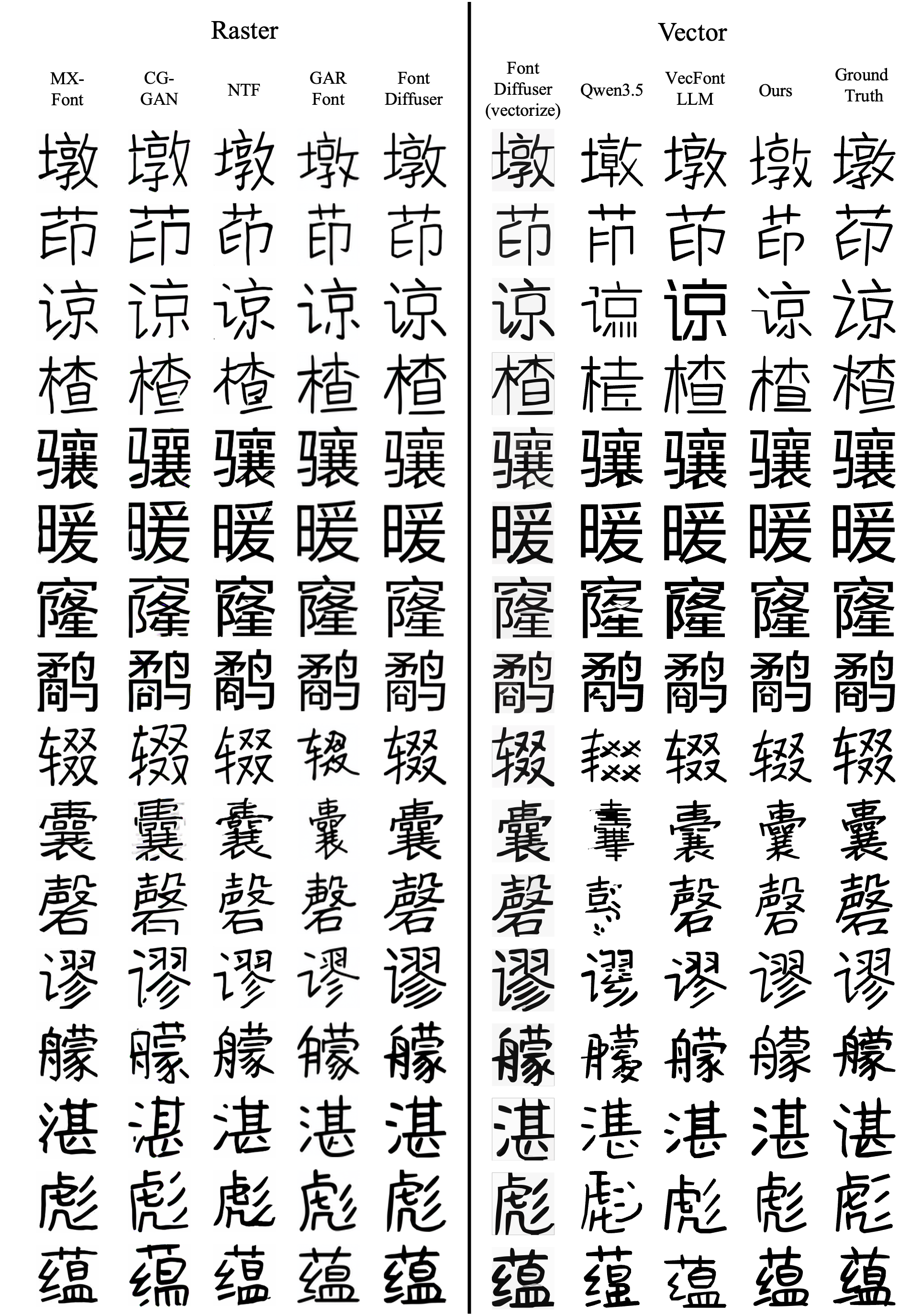}
    \caption{
    Additional qualitative comparisons with existing font generation methods on UFSC.
    }
  \label{fig:add_vis_ufsc1}
\end{figure*}
\begin{figure*}[t]
  \centering
    \includegraphics[width=0.85985\linewidth]{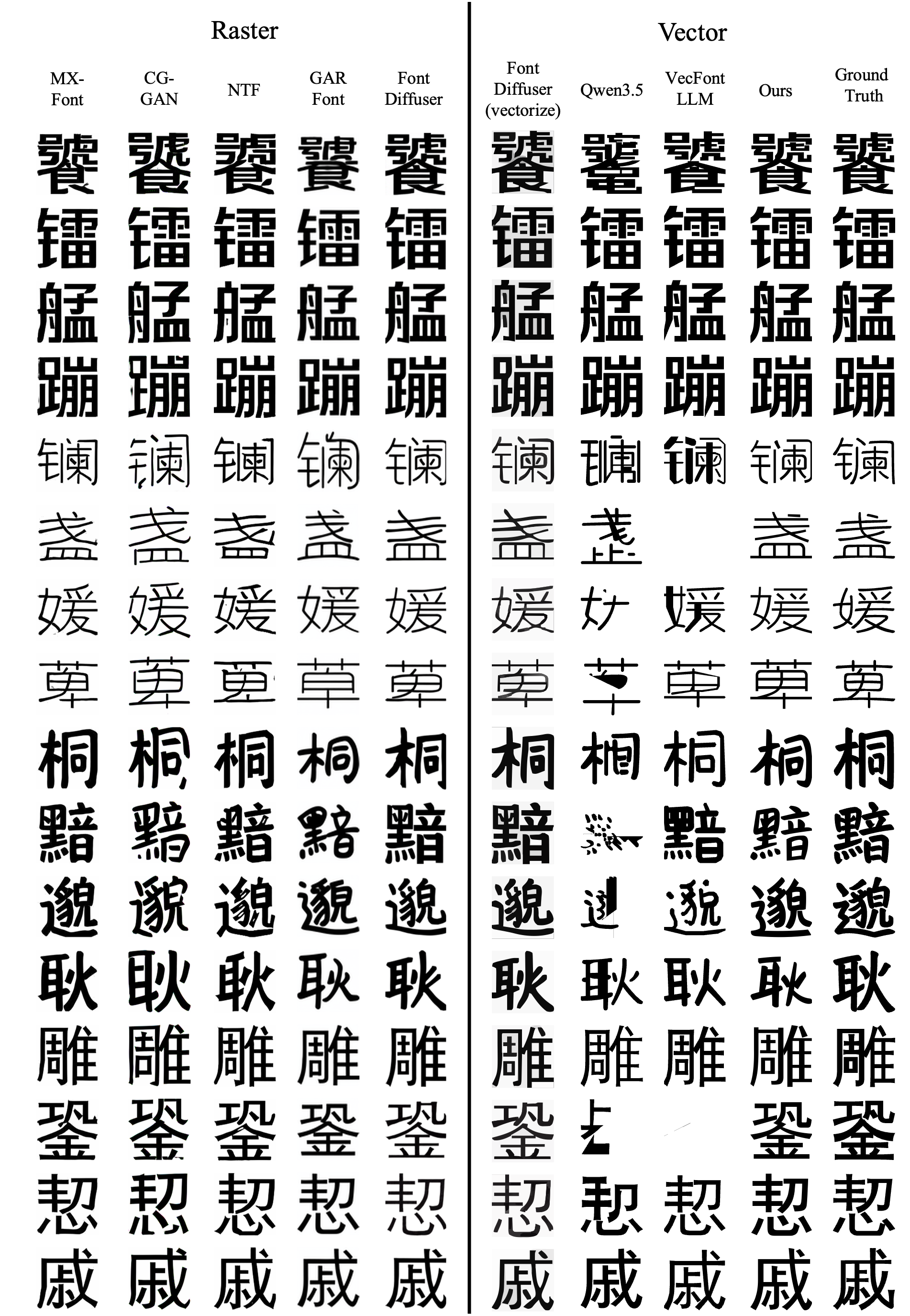}
    \caption{
    Additional qualitative comparisons with existing font generation methods on UFSC.
    }
  \label{fig:add_vis_ufsc2}
\end{figure*}
\begin{figure*}[t]
  \centering
    \includegraphics[width=0.79384\linewidth]{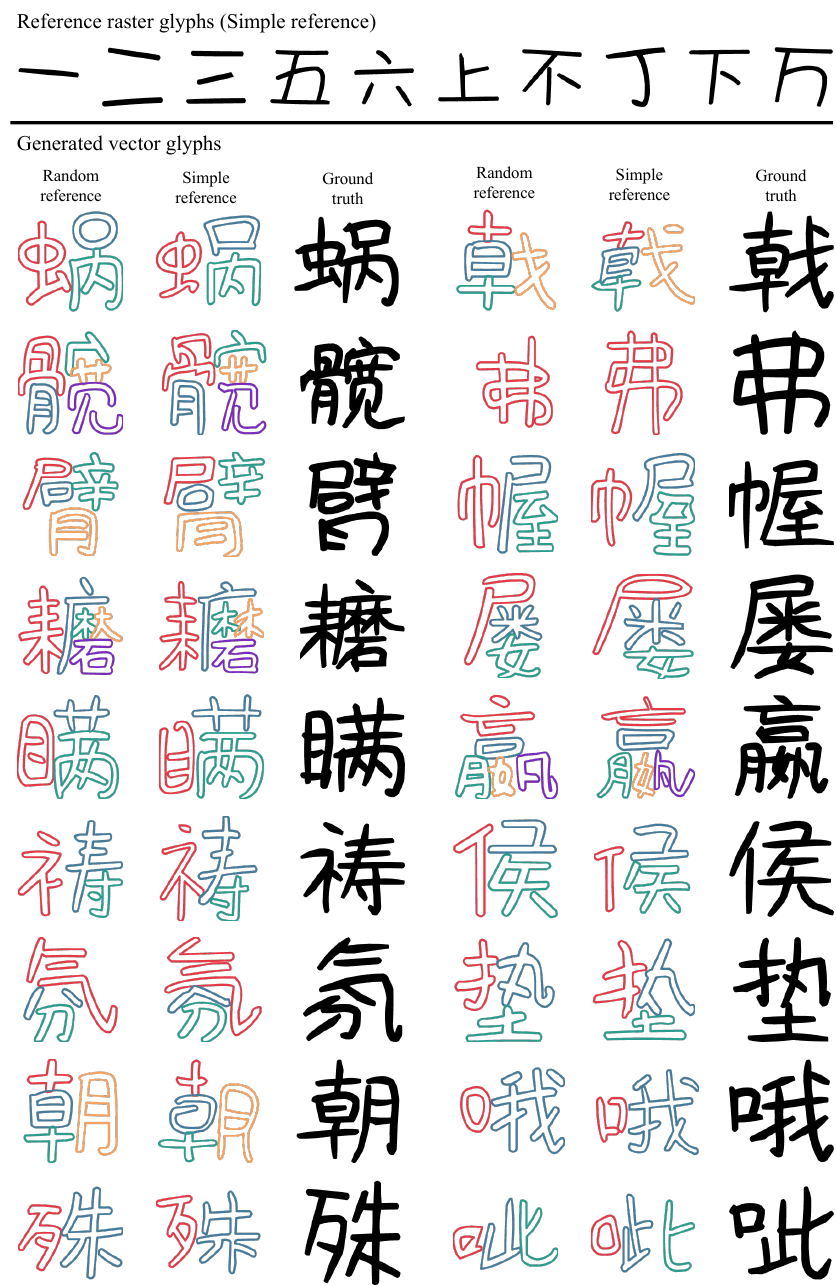}
    \caption{
    Generation with simple reference glyphs.
    Top: the fixed simple raster glyphs used as style references.
    Bottom: comparison between generation using randomly sampled references and using the fixed simple-glyph references.
    }
  \label{fig:vis_simple_ref}
\end{figure*}
\begin{figure*}[t]
  \centering
    \includegraphics[width=0.93936\linewidth]{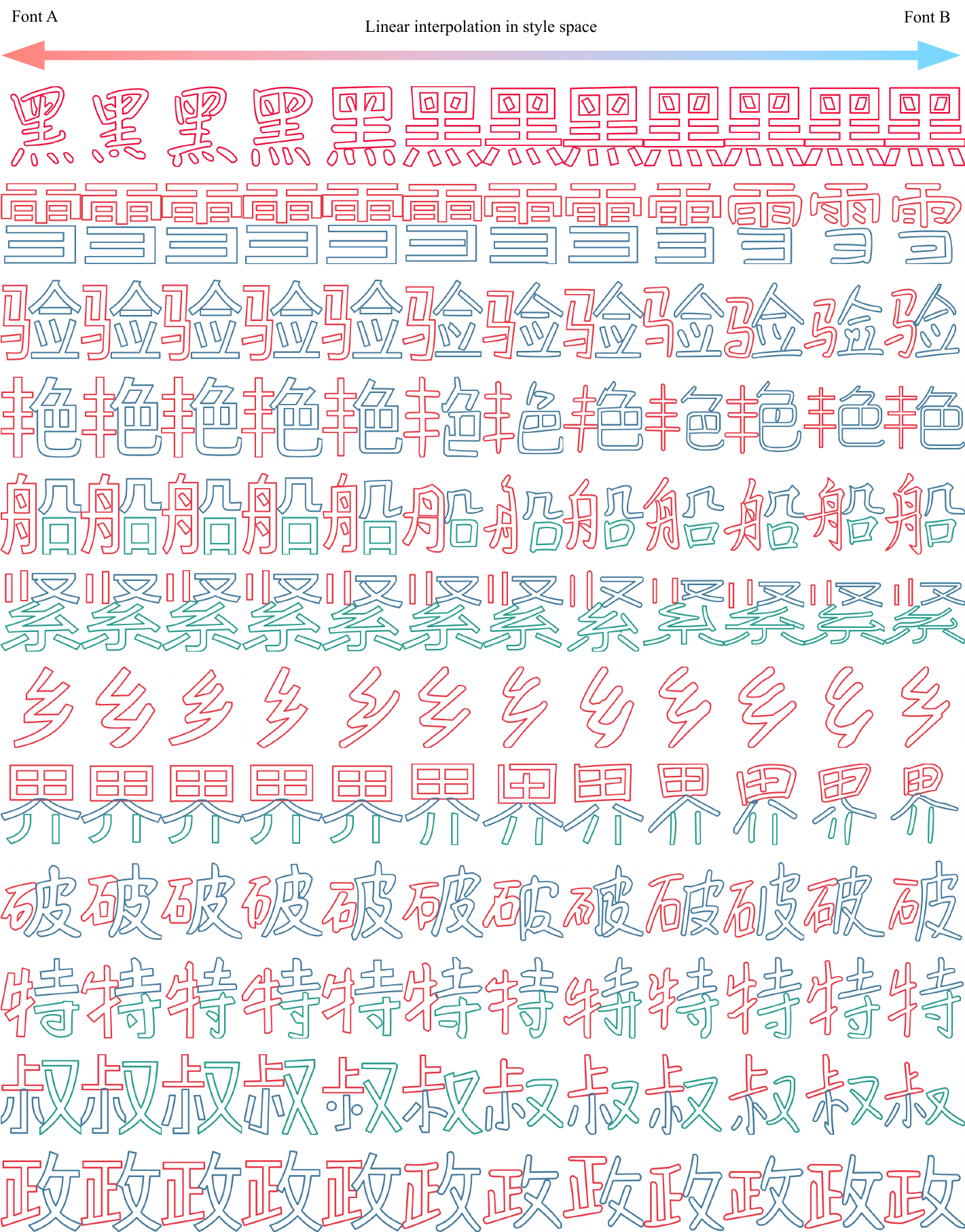}
    \caption{
    Continuous font style interpolation.
    The arrow indicates the interpolation direction between two font styles.
    Intermediate glyphs are generated by linearly interpolating style embeddings, showing smooth transitions of stroke characteristics and contour styles.
    }
  \label{fig:interpol}
\end{figure*}
\begin{figure*}[t]
  \centering
    \includegraphics[width=0.82992\linewidth]{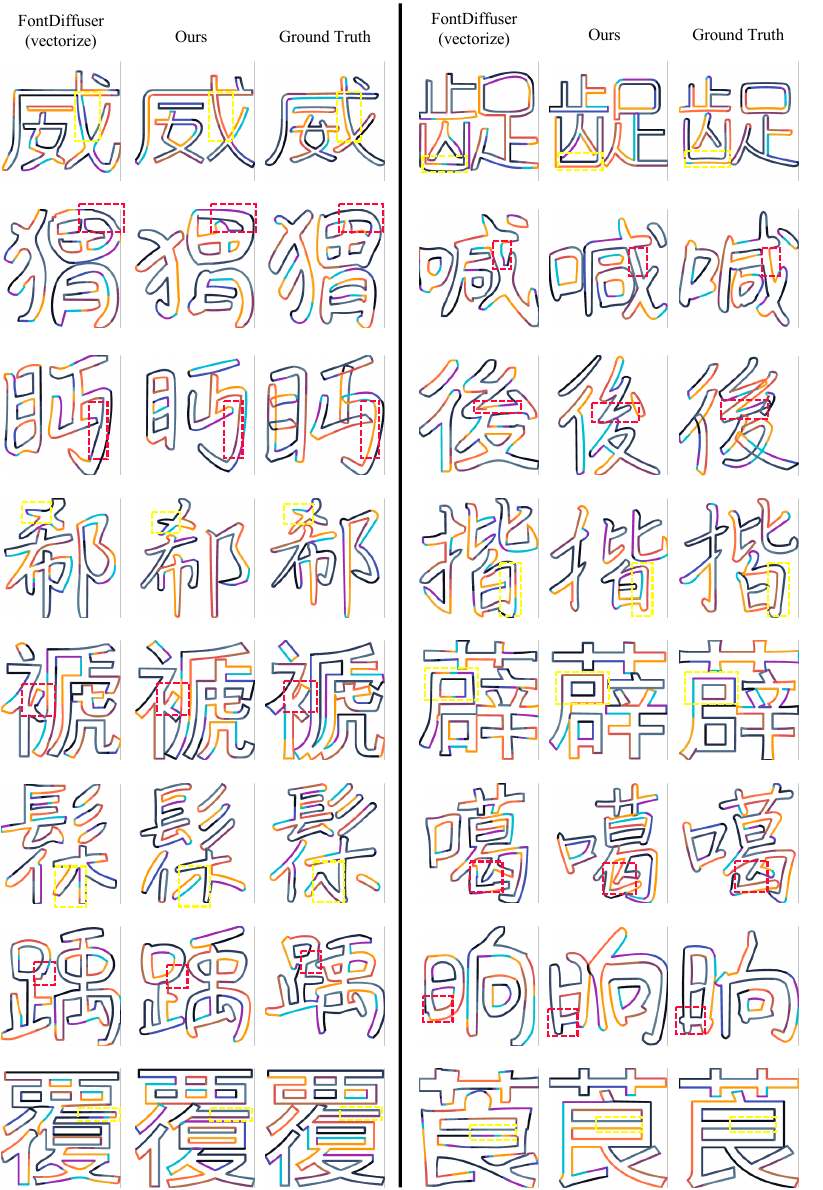}
    \caption{
    Comparison of vector curve quality between vectorization-based results and ours.
    Yellow dashed boxes indicate redundant curve constructions, and red dashed boxes indicate irregular curves.
    Vectorization-based results often contain extra curve fragments and irregular local shapes, whereas our method directly generates cleaner and smoother vector curves.
    }
  \label{fig:vector_curve_compare}
\end{figure*}
\begin{figure}[t]
  \centering
    \includegraphics[width=1.0\linewidth]{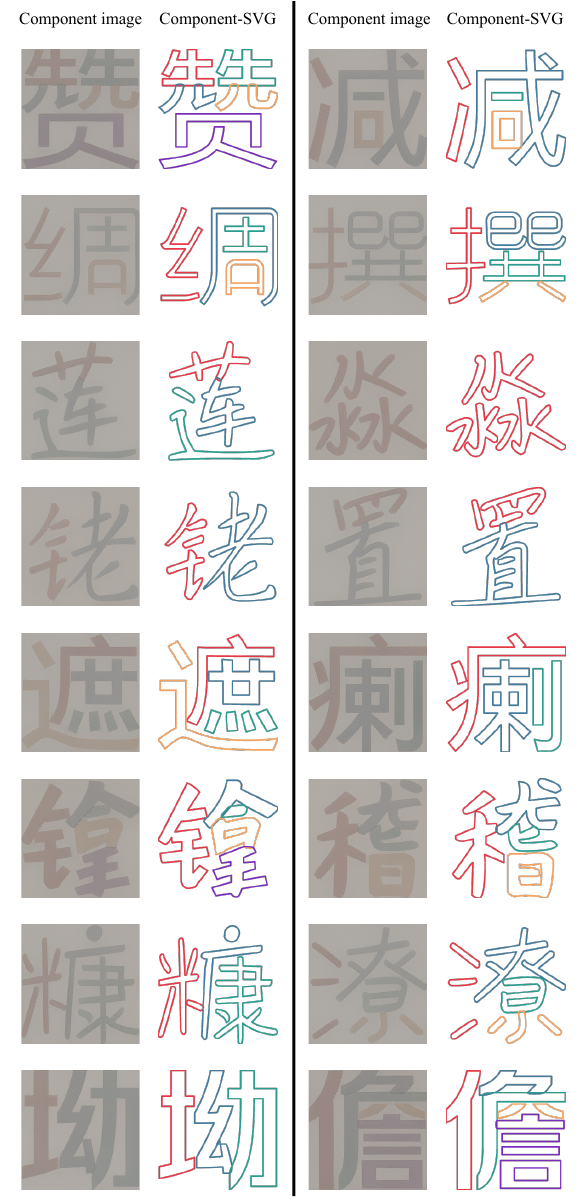}
    \caption{
    Additional qualitative results for raster--SVG consistency.
    For each sample, the left column shows the generated component image, and the right column shows the corresponding generated Component-SVG.
    The two modalities are highly consistent in component structure, stroke shape, and spatial layout, indicating that image tokens provide effective visual guidance for Component-SVG generation.
    }
  \label{fig:vis_consistency}
\end{figure}
\begin{figure}[t]
  \centering
    \includegraphics[width=0.8\linewidth]{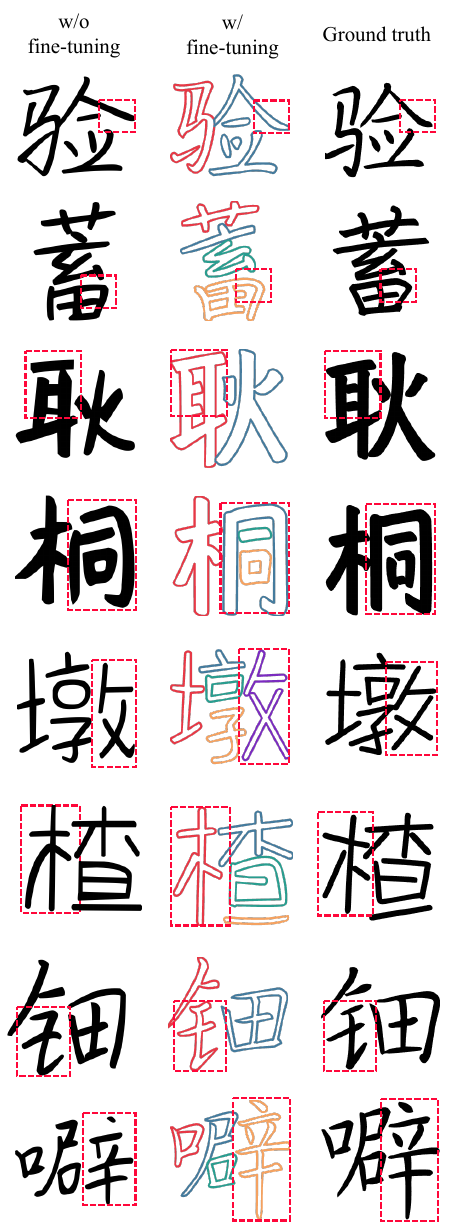}
    \caption{
    Visualization of font-specific fine-tuning on UFSC.
    A fixed subset of 60 characters is used for supervised fine-tuning across all unseen fonts, while the displayed target glyphs are other characters from the same fonts that are not included in the fine-tuning subset.
    Compared with the model without fine-tuning, the fine-tuned model better matches the target font style.
    Red dashed boxes highlight representative improvements in local stroke shapes and contour details.
    }
  \label{fig:finetune_vis}
\end{figure}

\section{Additional Experiments of CompVecFont}
\label{app:additional_experiments}

\subsection{Impact of Component Number on Generation Quality}
We further investigate the impact of character structural complexity by grouping glyphs according to the number of components.
As shown in Figure~\ref{fig:component_complexity}, we compare our component-level modeling strategy (Component Image + Component-SVG) with glyph-level supervision (Glyph Image + Whole-glyph SVG).
As the number of components increases, both methods experience performance degradation, indicating that characters with more complex structures remain challenging to generate.
However, our component-aware approach consistently achieves better performance across different complexity levels on FID, LPIPS, L1, RMSE, SSIM, and OCR accuracy.
The performance gap becomes more evident for characters containing more components, demonstrating that decomposing glyphs into reusable component structures effectively reduces the difficulty of modeling complex Chinese glyphs.
For characters with six components, the performance gap becomes smaller. 
This is mainly because our current component decomposition pipeline has limited capability in accurately separating extremely complex glyphs, resulting in fewer reliable samples.

\subsection{Additional Qualitative Comparisons}
We provide additional qualitative comparisons with existing font generation methods in Figures~\ref{fig:add_vis_ufsc1} and \ref{fig:add_vis_ufsc2}.
These examples cover diverse Chinese characters with different structural complexities and font styles.
Our method consistently generates complete glyph structures while preserving the style characteristics from the reference fonts.
Most raster-based methods produce visually reasonable glyphs but may suffer from irregular stroke boundaries and incomplete structures for complex characters.
FontDiffuser achieves relatively better raster results; however, its vectorized outputs obtained through raster-to-vector conversion may contain inaccurate line segments and discontinuous contours.
In contrast, our method directly learns structured Component-SVG representations, including curve parameters, resulting in smoother contours and more coherent vector glyphs.
These results further demonstrate the effectiveness of the proposed component-aware raster-vector generation framework for generating editable Chinese vector fonts.

\subsection{Generation with Simple Reference Glyphs}
To probe the boundary of style generalization, we further test our model using only a fixed set of structurally simple reference glyphs.
These glyphs contain only simple strokes and limited component structures, providing much less style information than randomly sampled reference characters.

Figure~\ref{fig:vis_simple_ref} compares the generated results using random references and simple-glyph references.
Even with these simple references, our model can still generate recognizable vector glyphs and preserve the overall font style, indicating that the learned style representation is not restricted to complex reference characters.
At the same time, compared with random references, generation from simple-glyph references may show weaker local style fidelity or structural errors on some complex target characters.
This suggests that simple glyphs already provide useful global style cues, while richer references are still beneficial for accurately generating structurally complex Chinese characters.

\subsection{Continuous Font Style Interpolation}
We evaluated whether our model learned a continuous style representation by performing font style interpolation.
Given two reference fonts, we linearly interpolated their style embeddings and used the interpolated representations to generate vector glyphs.
As shown in Figure~\ref{fig:interpol}, the generated glyphs exhibit a smooth transition between the two endpoint font styles.
The interpolation changes mainly affect font-specific characteristics, such as stroke thickness, curvature, and structural details, while preserving the underlying glyph composition.
These results demonstrate that our learned style representation captures continuous font variations.

\subsection{Comparison with Vectorization-based Curves}
We compare our generated vectors with vectorization-based results.
As shown in Figure~\ref{fig:vector_curve_compare}, FontDiffuser after vectorization often produces two types of artifacts: redundant curve constructions and locally irregular curves.
The former, highlighted by yellow dashed boxes, are mainly introduced by raster-to-vector conversion and appear as extra or fragmented contour structures.
The latter, highlighted by red dashed boxes, appear as unnatural local contour transitions.
In contrast, our method directly generates vector curves and thus produces cleaner and smoother contours that are closer to the ground truth.
This comparison further shows the advantage of direct Component-SVG generation over vectorization-based solutions for Chinese font generation.

\paragraph{Anchor-level evaluation.}
We supplement the curve visualizations with a quantitative evaluation inspired by VecFusion's vector metrics, adapted to anchors rather than all control points.
We compare all three methods on the same UFSC glyphs.
Metrics are first averaged within each font and then averaged equally across fonts.
All methods are compared with the same whole-glyph ground truth.
For VecFontLLM, we evaluate the supplied anchor-stage outputs rather than its final B\'ezier curves.

\paragraph{Metric definitions.}
Anchors comprise contour start points and line or curve endpoints, excluding B\'ezier handles; a repeated closing anchor is counted once per contour.
Anchor CD is the average of the two directed mean nearest-neighbor Euclidean distances between predicted and ground-truth anchors, divided by 511 for coordinate normalization.
We apply SVG transforms without per-glyph fitting or alignment.
The anchors-per-contour error is the absolute difference between predicted and ground-truth mean anchor counts per contour.
The contour-count error is the absolute difference in the number of subpaths, rather than XML path elements.

\begin{table}[t]
  \centering
  \resizebox{\columnwidth}{!}{%
  \begin{tabular}{@{}lccc@{}}
    \toprule
    Method & \makecell{Anchor CD\\$\downarrow$}
    & \makecell{Anchors/contour\\error $\downarrow$}
    & \makecell{Contour-count\\error $\downarrow$} \\
    \midrule
    Ours & 0.04059 & 6.525 & 1.173 \\
    \makecell[l]{FontDiffuser\\+ VTracer} & 0.04050 & 36.326 & 1.142 \\
    \makecell[l]{VecFontLLM\\(anchors)} & 0.04482 & 14.136 & 1.239 \\
    \bottomrule
  \end{tabular}%
  }
  \caption{Anchor-level vector evaluation on matched UFSC glyphs. All methods and ground truth use anchors only, excluding B\'ezier handles. VecFontLLM denotes its supplied anchor stage.}
  \label{tab:anchor_vector_metrics}
\end{table}

As shown in Table~\ref{tab:anchor_vector_metrics}, our method reduces the anchors-per-contour error by approximately 82\% relative to FontDiffuser + VTracer, while having slightly higher anchor CD and contour-count error.
It also achieves lower errors on all three metrics than the supplied VecFontLLM anchor-stage outputs.
These measurements characterize anchor geometry and contour complexity on this UFSC subset; they do not measure editing effort or guarantee correct topology.

\begin{figure}[H]
  \centering
  \includegraphics[width=\linewidth]{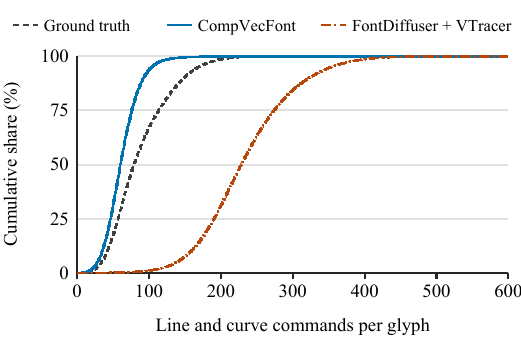}
  \caption{Cumulative distributions of line and curve counts on UFSC. At each count, the curve gives the percentage of glyphs at or below that count, averaged equally across the 12 fonts.}
  \label{fig:drawing_commands}
\end{figure}

\paragraph{Drawing commands per glyph.}
On the same UFSC subset as Table~\ref{tab:anchor_vector_metrics}, we count each line segment (\texttt{L}) and cubic B\'ezier segment (\texttt{C}) once, including implicit repetitions. We exclude moves (\texttt{M}) and closes (\texttt{Z}). The VecFontLLM anchor-stage output does not distinguish lines from curves or specify the final drawing commands.
Figure~\ref{fig:drawing_commands} shows that the median count is 79 for ground truth, 60 for CompVecFont, and 229 for FontDiffuser + VTracer. The corresponding 95th percentiles are 169, 104, and 353. CompVecFont thus uses fewer drawing commands than ground truth at both percentiles, while the vectorized baseline uses more.

\subsection{Visualization of Raster-SVG Consistency}
To further examine the consistency between raster and vector generation, we provide additional qualitative results in Figure~\ref{fig:vis_consistency}.
Each row compares the generated component image with the rendered result of the corresponding generated Component-SVG.
We observe that the two modalities are highly consistent in component layout, stroke shape, and relative spatial arrangement.
This suggests that the SVG branch effectively follows the visual guidance provided by image tokens, rather than generating vector structures independently from the content and style conditions.
These visual results are consistent with the quantitative consistency evaluation, and further support the role of image tokens as effective supervision for Component-SVG generation.

\subsection{Effect of Font-Specific Fine-Tuning}
To further evaluate font adaptation ability, we conduct a font-specific fine-tuning experiment on UFSC.
We select a fixed subset of 60 characters and use the same character set for supervised fine-tuning across all unseen fonts.
During fine-tuning, the style references and target glyphs are sampled from this 60-character subset.
For evaluation, we generate other characters from the same fonts that are not included in the fine-tuning subset.

Figure~\ref{fig:finetune_vis} compares the generated results before and after fine-tuning.
Without fine-tuning, the model generally preserves character structures but may not fully capture font-specific details.
After fine-tuning with only 60 characters, the generated glyphs show better agreement with the target font, especially in local stroke shapes and contour details.
The red dashed boxes highlight representative improvements in style consistency.
These results show that our model can adapt to unseen font styles with limited font-specific supervision and generalize the learned style to characters not used for fine-tuning.

\subsection{Component Reliability Metrics and Analysis}
\label{app:component_reliability_metrics}
\paragraph{Metric definitions.}
For each test character, we compare the predicted component IDs and component count with those specified in its predefined decomposition.
Component ID accuracy is the percentage of test glyphs for which all component IDs are correct; any incorrect ID makes the entire glyph incorrect.
Component number accuracy measures the percentage with the correct component count, regardless of ID correctness.
Valid SVG measures whether the generated SVG is parseable and renderable; it does not guarantee correct topology or component boundaries.

\paragraph{Black-and-white image guidance.}
Unlike component-colored images, black-and-white glyph images do not explicitly distinguish component identities or boundaries between touching components.
Recovering these structures remains difficult even when the overall glyph appearance is correct.
We attribute the low component ID and count accuracy of this variant to this ambiguity.

\paragraph{Comparison with vector-only generation.}
The full model has slightly lower component ID and count accuracy than the Component-SVG-only variant (0.9375 versus 0.9576 and 0.9449 versus 0.9620, respectively), while achieving a higher Valid SVG ratio (0.9999 versus 0.9966).
One possible explanation is that colors can blend where predicted component regions meet, making adjacent components harder to distinguish.

\begin{figure}[t]
  \centering
    \includegraphics[width=0.99218\linewidth]{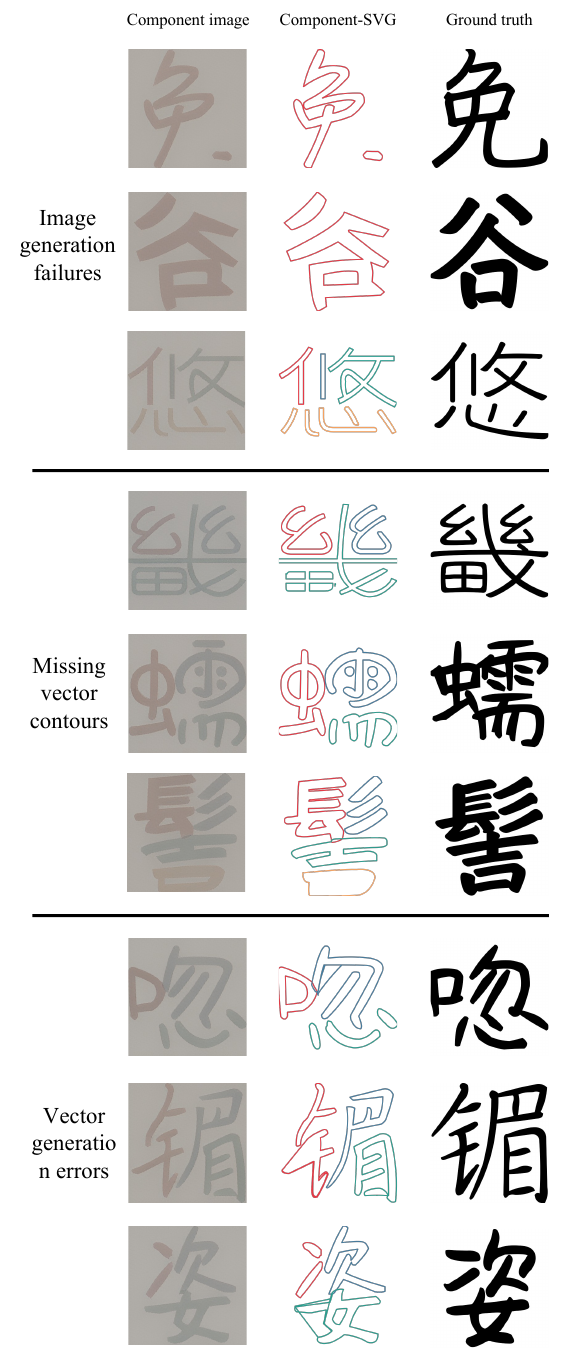}
    \caption{
    Failure cases of our Component-SVG generation.
    The examples are categorized into three types:
    (1) image generation failures, where inaccurate image tokens lead to incorrect glyph structures;
    (2) missing vector contours, where some contours are omitted during SVG generation;
    and (3) vector generation errors, where generated contours or component layouts deviate from the ground-truth glyph.
    }
  \label{fig:failure_cases}
\end{figure}

\section{Failure Case Analysis}
\label{app:failure}

Although our method achieves strong performance in Chinese vector font generation, some failure cases remain.
We categorize the main failure modes into three types, as shown in Figure~\ref{fig:failure_cases}.

First, errors may originate from image token generation.
Since image tokens provide visual guidance for Component-SVG generation, inaccurate raster images can propagate errors to the vector generation stage, leading to incorrect glyph structures.

Second, the generated Component-SVGs may miss certain contours.
These cases usually occur when the autoregressive SVG generation process fails to complete required component structures, resulting in incomplete vector glyphs.

Third, some failures are caused by inaccurate vector structure generation.
Although the major components are generated, local contour geometry may deviate from the target glyph, leading to structural inconsistencies.

\end{document}